%% file: main.tex
\documentclass[lettersize,journal]{IEEEtran}
\usepackage{cite}
\usepackage{moreverb,url}
\usepackage{booktabs}
\usepackage{siunitx}
\usepackage{multirow}
\usepackage{graphicx}
\usepackage{array}
\usepackage{pifont}
\usepackage{amssymb}
\usepackage{amsmath}
\usepackage{subfigure}
\usepackage{tabularx}
\usepackage{comment}
\usepackage{placeins}
\usepackage{balance}
\usepackage{mathtools} 
\usepackage{stmaryrd}
\usepackage{color}
\usepackage{colortbl}
\usepackage[dvipsnames]{xcolor}
\usepackage{caption}
\usepackage{bbding}
\usepackage[colorlinks,bookmarksopen,bookmarksnumbered,citecolor=red,urlcolor=red]{hyperref}
\usepackage{arydshln}
\usepackage{tikz} 
\newcommand\BibTeX{{\rmfamily B\kern-.05em \textsc{i\kern-.025em b}\kern-.08em
T\kern-.1667em\lower.7ex\hbox{E}\kern-.125emX}}

\definecolor{C1}{HTML}{ECA8A9}
\definecolor{C2}{HTML}{74AED4}
\definecolor{C3}{HTML}{D3E2B7}
\definecolor{C4}{HTML}{CFAFD4}
\definecolor{C5}{HTML}{F7C97E}
\definecolor{C6}{HTML}{E8D5C4}
\definecolor{C7}{HTML}{EEEEEE}
\definecolor{C8}{HTML}{BCEE68}
\definecolor{bestgreen}{HTML}{9ED9B2}
\definecolor{secondgreen}{HTML}{E2F3E7}
\newcommand{\best}[1]{\cellcolor{bestgreen}\textbf{#1}}
\newcommand{\second}[1]{\cellcolor{secondgreen}\textbf{#1}}

\definecolor{tabfirst}{rgb}{1, 0.75, 0.7}
\definecolor{tabsecond}{rgb}{1, 0.85, 0.65}
\definecolor{tabthird}{rgb}{1, 0.96, 0.7}
\definecolor{cvprblue}{rgb}{0.21,0.49,0.74}
\begin{document}

\title{EventGS-SLAM: Event-Guided RGB-D Gaussian Splatting SLAM under Motion Blur and Low Illumination}

\author{Tianchen Deng, Zihao Tang, Xinbu Zhou, Wentao Zhao, Siting Zhu, Wenhua Wu, Hesheng Wang~\IEEEmembership{Fellow,~IEEE}, Jingchuan Wang}

\maketitle

\makeatletter
\begingroup
\renewcommand*{\@makefnmark}{}
 \footnotetext{Tianchen Deng, Zihao Tang, Xinbu Zhou, Wentao Zhao, Siting Zhu, Wenhua Wu, Hesheng Wang, Jingchuan Wang are with Institute of Medical Robotics and Department of Automation, Shanghai Jiao Tong University, and Key Laboratory of System Control and Information Processing, Ministry of Education, Shanghai 200240, China.  }

\endgroup
\makeatother



\begin{abstract}
Motion blur and low illumination degrade tracking and mapping.
Neuromorphic event cameras encode brightness changes as
asynchronous events.
We present EventGS-SLAM, an event-guided RGB-D Gaussian
SLAM system coupling luminance reconstruction, learned
tracking, and multi-submap optimization.
An adapted event--image reconstruction network estimates latent luminance as a shared structural observation.
Gaussian mapping decouples luminance and chrominance supervision: reconstructed luminance supervises rendered luminance, RGB observations provide chrominance, and depth constrains geometry.
For tracking, we adapt a foundation model-based tracking network through event-guided training on event-camera sequences containing motion-blurred image observations.
Its learned cross-view predictions provide a camera-motion estimate, which is refined against the active Gaussian submap using pixel-level luminance, chrominance, and depth residuals.
For global consistency, an incremental frame-level pose graph combines sequential odometry, multi-baseline constraints, and loop closures across submaps.
Loop candidates are re-searched and re-validated after trajectory correction to recover additional long-range constraints.
Corrected frame poses then guide internal Gaussian re-optimization within each submap, propagating trajectory corrections into local map structure rather than only rigid submap placement.
Experiments on motion-blurred and low-light sequences demonstrate improved trajectory accuracy and dense reconstruction quality relative to the evaluated baselines.
The code and dataset will be made publicly available at \url{https://github.com/dtc111111/EventGS-SLAM}.
\end{abstract}


\section{Introduction}
\label{sec:intro}

Dense simultaneous localization and mapping (SLAM) requires accurate camera motion estimation together with a spatially coherent scene representation~\cite{cadena2016past}.
RGB-D observations provide metric geometry for camera tracking and dense reconstruction~\cite{kinectfusion,elasticfusion}.
More recently, 3D Gaussian Splatting (3DGS)~\cite{3dgs} has emerged as an explicit, differentiable representation for high-quality scene reconstruction and efficient rendering.
These properties have motivated Gaussian SLAM systems that use rendered appearance and depth to support camera tracking and map optimization~\cite{splatam,monogs,gaussianslam}.

Fast camera motion and low illumination pose significant challenges to these frame-based systems.
Motion blur suppresses spatial image structure, while low-light observations weaken the photometric constraints available for pose estimation and map optimization.
Such degradations can affect both camera tracking and the Gaussian structure and appearance reconstructed from unreliable observations.
Although metric depth supplies complementary geometric constraints, it does not recover the appearance information lost in degraded RGB images.
Addressing these conditions therefore requires reliable observation construction as well as mechanisms for correcting errors already absorbed into the map.

Inspired by the retina, event cameras are neuromorphic
vision sensors that encode local brightness changes as
asynchronous events rather than capturing complete images
at fixed intervals.
Each event records the location, timing, and polarity of
a brightness change, preserving temporal information that
complements conventional images under fast motion and
challenging illumination~\cite{gallego2022event,lichtsteiner2008128}.
Recent systems, including EN-SLAM~\cite{enslam} and EGS-SLAM~\cite{egsslam}, have demonstrated the potential of combining events with RGB-D observations for dense neural and Gaussian SLAM.
However, translating the advantages of neuromorphic sensing
into dense SLAM requires bridging asynchronous change
measurements and persistent scene representations.
Events encode brightness changes rather than absolute
luminance or chrominance.
The system-design question addressed here is how to turn
these temporal cues into reliable guidance for Gaussian
reconstruction and the training of a blur-adapted tracking
network, while preserving complementary color and depth
information and maintaining consistency across Gaussian
submaps.

Three connected requirements guide our design: reliable Gaussian supervision, learned tracking adapted to motion blur, and trajectory-consistent correction across submaps.
First, event-guided luminance should not replace every other observation indiscriminately: RGB remains the source of chrominance, and depth supplies metric geometry.
Second, learned cross-view motion estimation must account for degraded observations before local map-based refinement can accurately align an incoming frame.
Third, correcting the trajectory must also address errors already integrated into the Gaussian structure.
For example, LoopSplat~\cite{loopsplat} applies rigid transformations to Gaussian submaps after pose-graph optimization.
Such transformations update submap placement while preserving internal structure, motivating further refinement when inaccurate poses have also affected the Gaussian structure within a submap.

To address these requirements, we propose \textbf{EventGS-SLAM}, a unified event-enhanced RGB-D Gaussian SLAM system for camera tracking and dense mapping under motion blur and low illumination.
We adapt an event--image reconstruction network based on eSL-Net~\cite{eslnet} and use its latent luminance estimate as a shared structural observation.
For Gaussian mapping, we decouple luminance and chrominance supervision instead of supervising all appearance channels using degraded RGB observations.
Specifically, reconstructed luminance supervises rendered luminance, RGB observations supply chrominance, and depth constrains scene geometry.
This design reduces reliance on corrupted RGB intensity while retaining the available color and geometric information.

For camera tracking, we adapt a foundation model-based tracking network~\cite{mast3r,mast3rslam} through event-guided training on the DEV dataset, targeting cross-view motion estimation under motion blur.
This is a separate learned component from the luminance frontend: one reconstructs structural observations, while the other learns cross-view predictions for recovering camera motion.
The trained tracker supplies the incoming frame's pose estimate, which is subsequently refined against the fixed active Gaussian submap through pixel-level rendering residuals.
Event guidance therefore contributes to tracking-network training as well as to the structural observations used in Gaussian pose refinement.

For long-sequence consistency, we organize the reconstruction into multiple Gaussian submaps and connect their frame poses through an incremental graph containing sequential odometry, multi-baseline constraints, and loop closures.
After pose-graph optimization, loop candidates are re-searched and re-validated using the corrected trajectory, allowing the system to identify additional constraints that may have been missed under earlier drift.
The corrected frame poses subsequently guide re-optimization of the internal Gaussian parameters within each submap.
This staged procedure propagates global trajectory corrections to both submap placement and local map structure, rather than stopping at rigid map relocation.
We evaluate the system on motion-blurred and low-light sequences, examining trajectory accuracy and dense reconstruction quality.

The main contributions of this work are summarized as follows:
\begin{itemize}
\item We propose EventGS-SLAM, a unified event-enhanced RGB-D Gaussian SLAM system for robust camera tracking and dense mapping under motion blur and low illumination.
\item We couple event-guided latent luminance reconstruction with luminance--chrominance-decoupled Gaussian mapping, reducing the influence of degraded RGB intensity on tracking and mapping.
\item We adapt a foundation model-based tracking network through event-guided training for motion-blurred observations and refine its pose estimates through pixel-level Gaussian optimization.
\item We couple pose-graph optimization across submaps with corrected-trajectory loop re-search and internal Gaussian refinement for global trajectory--map consistency.
\end{itemize}

\section{Related Work}
\label{sec:related}

\subsection{Dense Visual SLAM and 3D Gaussian SLAM}

\noindent\textbf{Traditional SLAM.}
SLAM has been an active research field for the past two decades, aiming to simultaneously estimate camera poses and reconstruct the surrounding environment for autonomous robots~\cite{cadena2016past}. Traditional visual SLAM methods, such as ORB-SLAM~\cite{orbslam}, estimate accurate camera trajectories by extracting and matching sparse visual features, and usually represent the scene with sparse point clouds. Direct methods, such as DTAM~\cite{dtam} and DSO~\cite{dso}, optimize camera motion through photometric alignment, while RGB-D SLAM systems further exploit metric depth measurements to achieve dense reconstruction~\cite{kinectfusion,elasticfusion}. Some learning-based methods, such as DROID-SLAM~\cite{droidslam}, integrate deep networks with geometric optimization to improve camera tracking and mapping.  Although these methods have achieved remarkable progress, their map representations are often limited in dense appearance modeling and photorealistic rendering.

\noindent\textbf{NeRF-based SLAM.}
With the development of neural radiance fields~\cite{NeRF}, neural implicit representations have been introduced into dense SLAM to improve reconstruction quality and view synthesis capability. iMAP~\cite{imap} pioneered the use of a single multi-layer perceptron to represent the scene in an online SLAM system, while NICE-SLAM~\cite{niceslam} introduced hierarchical feature grids for scalable implicit mapping. ESLAM~\cite{eslam} and Co-SLAM~\cite{coslam} further improved reconstruction efficiency and accuracy using tri-plane features and joint coordinate-parametric encoding. NeSLAM~\cite{neslam} combines neural implicit mapping with self-supervised feature tracking and depth completion and denoising. Some methods, such as PLGSLAM~\cite{plgslam}, proposed progressive scene representations that dynamically allocate local neural fields for incremental mapping. Go-SLAM~\cite{goslam} and Loopy-SLAM~\cite{loopyslam} incorporated loop closure to improve long-term trajectory consistency, while SNI-SLAM~\cite{snislam} leveraged semantic information to enhance scene understanding. In related neural reconstruction work, ProSGNeRF~\cite{prosgnerf} combines progressive dynamic scene graphs with foundation-model priors to model large-scale urban scenes and moving objects. A recent survey~\cite{3dscenerepresentation} also provides a systematic discussion of 3D scene representations for robotics, from geometric maps to neural and foundation-model-based representations. However, NeRF-based SLAM systems usually depend on implicit neural features and iterative optimization, which can limit real-time performance, scalability, and efficient map updating in online robotic applications.

\noindent\textbf{GS-based SLAM.}
Recently, 3D Gaussian Splatting~\cite{3dgs} has emerged as an explicit and efficient scene representation for real-time neural rendering. By representing the scene with anisotropic Gaussian primitives, 3DGS enables fast differentiable rendering and high-fidelity appearance reconstruction. Motivated by these advantages, several works have successfully combined 3D Gaussian Splatting with SLAM. SplaTAM~\cite{splatam}, MonoGS~\cite{monogs}, Gaussian-SLAM~\cite{gaussianslam}, and other methods~\cite{gsslam,sgsslam} use 3D Gaussians for online camera tracking and dense mapping. Voxelized Gaussian representations~\cite{deng2026voxelized} reduce map redundancy, while MG-SLAM~\cite{mgslam} exploits Manhattan-world structural priors to improve geometric completeness. For global consistency, LoopSplat~\cite{loopsplat} supports submap-level pose-graph correction and an additional global map refinement stage, while Splat-SLAM~\cite{splatslam} adapts its Gaussian map to updated keyframe poses and depths. MBA-SLAM~\cite{mbaslam} explicitly models exposure-time camera motion to handle blurred observations. Nevertheless, these systems primarily rely on frame-based RGB or RGB-D measurements, whose photometric information can remain unreliable under severe motion blur and low illumination, affecting both pose estimation and Gaussian map optimization.

\subsection{Event-based Visual SLAM}

Event cameras are neuromorphic vision sensors that
asynchronously detect pixel-wise brightness changes with
microsecond-level temporal resolution and high dynamic range,
making them suitable for challenging scenarios involving
motion blur, aggressive motion, and HDR illumination~\cite{lichtsteiner2008128,gallego2018tracking,mueggler2018continuous}. However, the sparse, asynchronous, and motion-dependent nature of event streams requires dedicated representations or measurement models for integration into frame-based VO/SLAM pipelines. Therefore, establishing accurate and stable data association from event data or event representations is a central challenge for event-based VO/SLAM.

Existing event-based VO/SLAM methods can be broadly divided into model-based and learning-based methods. Model-based methods explicitly construct geometric or photometric constraints from event streams. From the perspective of event data processing, they can be further categorized into feature-based and direct methods. Feature-based methods extend conventional corner detectors such as Harris and FAST to event data, and use the detected event features for geometric pose estimation~\cite{harris1988combined,rosten2006machine,alzugaray2018asynchronous,li2019fa,hadviger2021feature}. Although these methods can benefit from mature geometric solvers, event features are sensitive to motion patterns and may become unstable when the event rate changes abruptly. Direct methods instead process raw events or event representations by building photometric, geometric, or motion-compensation constraints. Kim et al.~\cite{kim2016realtime} proposed an early direct event-based SLAM system that jointly estimates camera motion, scene structure, and image intensity. EVO~\cite{rebecq2017evo} aligns a reconstructed local 3D map with event locations for real-time event-based tracking and mapping, while ESVO~\cite{zhou2021event} exploits stereo event constraints for visual odometry. Later methods further improve event-based VO/SLAM by incorporating multi-view event reconstruction, IMU measurements, and tightly coupled optimization~\cite{ghosh2022multi,chen2023esvio,niu2024imu,niu2025esvo2}. However, direct methods can still be affected by aggressive motion, artificial light flicker, and excessive non-edge events in complex HDR scenes, which weakens the underlying photometric or spatio-temporal consistency assumptions.

Learning-based event VO/SLAM methods have recently been explored to improve event data association and generalization. Early approaches use neural networks to predict optical flow, depth, and ego-motion from event representations~\cite{zhu2019unsupervised,ye2020unsupervised}. DEVO~\cite{klenk2024deep} extends deep patch-based visual odometry to event cameras by learning patch selection and association on voxel-based event representations, showing improved generalization across different datasets. To recover metric scale and improve practical applicability, DEIO~\cite{guan2025deio} integrates event and IMU measurements, while Stereo-DEVO~\cite{zhong2025deep} introduces stereo event associations and bundle adjustment for online metric-scale visual odometry. These methods demonstrate the potential of deep networks for robust event-based tracking, especially in aggressive motion and nighttime HDR scenarios.

Beyond trajectory estimation and sparse or semi-dense mapping, recent methods have extended event-based SLAM to dense neural scene representations. EN-SLAM~\cite{enslam} integrates event and RGB-D observations into an implicit dense SLAM framework, while EGS-SLAM~\cite{egsslam} incorporates events into RGB-D Gaussian SLAM. MotionGS-SLAM~\cite{motiongsslam} uses event-modulated Gaussian rendering to account for motion blur, and IncEventGS~\cite{inceventgs} performs incremental Gaussian reconstruction from a single event camera without known poses. Within this setting, our method emphasizes reliable luminance observations shared by tracking and mapping, while retaining complementary temporal, geometric, and chrominance information.

\subsection{Event-guided Neural Reconstruction and Rendering}

Event-assisted image recovery~\cite{pan2019bringing,eslnet} exploits the complementary information in events and images to restore degraded observations. Recent works have further explored the integration of event cameras into neural reconstruction and rendering. Early event-based NeRF methods, such as E-NeRF~\cite{klenk2023nerf} and EventNeRF~\cite{rudnev2023eventnerf}, formulate event supervision by minimizing the difference between rendered brightness changes and observed brightness changes derived from accumulated events. Building upon this idea, Robust e-NeRF~\cite{low2023robust} introduces a more realistic event imaging model by considering factors such as refractory periods and event noise, improving the robustness of event-based neural rendering. Beyond directly reconstructing radiance fields from events, several methods incorporate event measurements into image-based NeRF frameworks. For example, E2NeRF~\cite{qi2023e2nerf} and EvDeblurNeRF~\cite{cannici2024mitigating} combine event supervision with blur-formation models to address motion blur in image-based reconstruction, while event-guided dynamic reconstruction methods~\cite{ma2023deformable,bhattacharya2024evdnerf} leverage the high temporal resolution of event cameras to model fast-moving objects and deformable scenes.

These methods demonstrate the value of event streams for reconstruction and rendering under degraded visual conditions, but differ in their sensing setups, pose assumptions, and optimization objectives. Our RGB-D SLAM system uses an adapted eSL-Net model~\cite{eslnet} to provide shared luminance observations for camera tracking and Gaussian mapping. Tracking combines reconstructed luminance, metric depth, and an event time surface, while mapping separately supervises rendered luminance with the reconstruction, chrominance with the original RGB observations, and geometry with depth. For global consistency, we re-search and revalidate loops after pose-graph correction and then use the corrected frame poses to re-optimize the internal Gaussian parameters of each submap.

\section{Method}
\label{sec:method}

\begin{figure*}[!t]
    \centering
    \includegraphics[width=\textwidth]{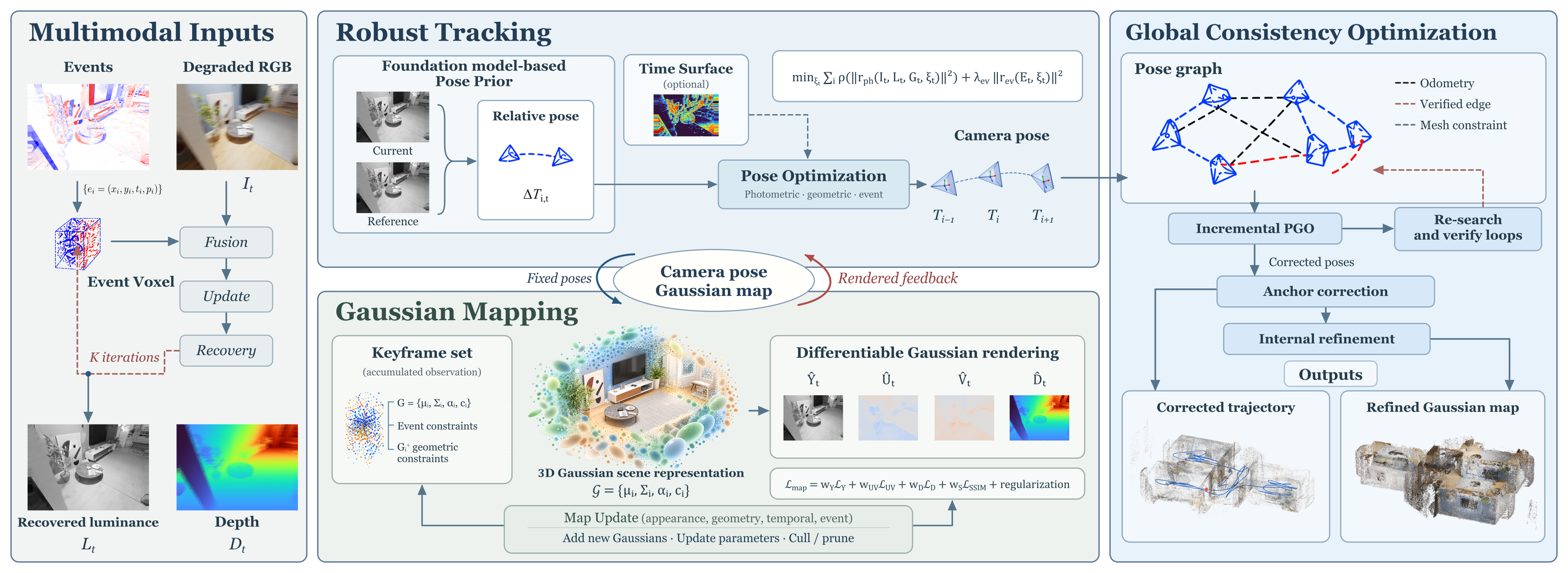}
    \caption{Overview of EventGS-SLAM, comprising camera tracking,
    Gaussian mapping, and global consistency optimization.
    An adapted event--image frontend provides shared luminance
    observations for tracking and mapping.}
    \label{fig:pipeline}
\end{figure*}

\subsection{System Overview}

\label{sec:method_overview}

We consider a static scene observed by a calibrated RGB-D camera and an event camera, with spatial calibration and temporal synchronization provided.
At frame $k$, the observations comprise an RGB image $\mathbf C_k$, metric depth $D_k$, and an associated event set $\mathcal E_k$.
Each event $e_m=(\mathbf u_m,t_m,p_m)$ records a pixel location, timestamp, and polarity $p_m\in\{-1,+1\}$.
Our outputs are camera-to-world poses $\mathbf T_k\in\mathrm{SE}(3)$ and a collection of Gaussian submaps $\{\mathcal G_s\}$.
The first camera frame defines the world coordinate system.
For two frames $i$ and $j$, $\mathbf T_{ji}=\mathbf T_j^{-1}\mathbf T_i$ transforms points from camera $i$ to camera $j$.

Following the explicit representation of 3DGS~\cite{3dgs}, each Gaussian has a center $\boldsymbol\mu_n$, rotation $\mathbf R_n$, scale vector $\mathbf s_n$, opacity $o_n$, and color parameters $\mathbf c_n$.
Its covariance is $\boldsymbol\Sigma_n=\mathbf R_n\operatorname{diag}(\mathbf s_n^2)\mathbf R_n^\top$, with the square applied elementwise.
We denote differentiable rendering by
\begin{equation}
 (\bar{\mathbf C}_k,\bar D_k,\bar A_k)
 =\mathcal R(\mathcal G_s,\mathbf T_k),
 \label{eq:method_render}
\end{equation}
where the outputs are rendered RGB, depth, and accumulated opacity, respectively.
Bars indicate rendered quantities, whereas $\hat L_k$ denotes reconstructed latent luminance.

As shown in Fig.~\ref{fig:pipeline}, EventGS-SLAM consists of
event-guided luminance reconstruction, camera tracking,
Gaussian mapping, and global consistency optimization.
These components operate through offline learning, online
local estimation, and global correction.
Offline, we adapt the event--image luminance network $F_\theta$. Separately, we adapt a foundation model-based tracking network $\mathcal N_\eta$ through event-guided training on the DEV dataset for motion-blurred observations.
The two networks address different tasks: $F_\theta$ constructs structural observations, while $\mathcal N_\eta$ learns the cross-view representation used for camera-motion estimation.
At run time, $F_\theta$ provides $\hat L_k$, and $\mathcal N_\eta$ together with its pose-recovery procedure provides the incoming frame's initial pose.
With the networks and active Gaussian submap fixed, pixel-level rendering residuals refine this pose using reconstructed luminance, RGB chrominance, and metric depth.
Mapping then fixes the estimated pose and updates the Gaussian parameters using these separate supervision channels.
Across submaps, an incremental frame-level pose graph corrects the trajectory and guides loop re-search; rigid placement updates are followed by pose-guided refinement of internal Gaussian parameters.
Thus, luminance-network adaptation, event-guided tracking-network training, online pose/map updates, and multi-submap global refinement are distinct optimization stages rather than a single end-to-end objective.

\subsection{Event-Guided Latent Luminance Reconstruction}
\label{sec:method_luminance}

Motion blur averages appearance over exposure, whereas
neuromorphic event sensors retain the timing and polarity
of local brightness changes.
Under the ideal event-generation model~\cite{gallego2022event}, an event is triggered when the log-luminance change reaches a contrast threshold $c>0$:
\begin{equation}
 \log L(\mathbf u_m,t_m)-\log L(\mathbf u_m,t_m^{\mathrm{prev}})=p_m c.
 \label{eq:method_event_model}
\end{equation}
Let $E_k(\mathbf u,t)$ be the signed event accumulation from the reference time $t_k$ to $t$.
For exposure interval $\mathcal I_k$ of duration $\Delta_k$, the ideal event--image relation~\cite{pan2019bringing} is
\begin{equation}
 B_k(\mathbf u)
 =\frac{L(\mathbf u,t_k)}{\Delta_k}
 \int_{\mathcal I_k}\exp\!\big(cE_k(\mathbf u,t)\big)\,dt,
 \label{eq:method_exposure}
\end{equation}
where $B_k$ is the observed image luminance.
This relation motivates using event timing to recover a latent luminance observation from an exposure-integrated image.

We use eSL-Net~\cite{eslnet} as the reconstruction backbone, retaining its unfolded sparse-learning design rather than proposing a new network architecture.
Events are represented by a voxel tensor $\Psi(\mathcal E_k)$ with 20 temporal bins for each polarity, giving 40 channels.
Writing $F_\theta$ for the event--image reconstruction frontend and its luminance output, we obtain
\begin{equation}
 \hat L_k=F_\theta\!\left(\mathbf C_k,\Psi(\mathcal E_k)\right).
 \label{eq:method_luminance_reconstruction}
\end{equation}
We adapt the pretrained model using paired motion-blurred and corresponding normal-condition images from the target domain.
For reference luminance $L_k^{\mathrm{ref}}$, the adaptation objective combines a Charbonnier reconstruction term and a frozen DINOv2 feature term~\cite{dinov2}:
\begin{equation}
 \begin{aligned}
 \mathcal L_{\mathrm{rec}}={}&
 \frac{1}{|\Omega|}\sum_{\mathbf u\in\Omega}
 \sqrt{\big(\hat L_k(\mathbf u)-L_k^{\mathrm{ref}}(\mathbf u)\big)^2+\epsilon^2}
 \\
 &+\lambda_p\left\|\phi(\hat L_k)-\phi(L_k^{\mathrm{ref}})\right\|_2^2,
 \end{aligned}
 \label{eq:method_reconstruction_loss}
\end{equation}
where $\Omega$ is the image domain and $\phi$ is the fixed feature extractor.
The network parameters are optimized during adaptation and kept fixed during SLAM.
The resulting $\hat L_k$ is supplied as a fixed observation to the mapping and tracking modules described next.
Reconstruction can remain uncertain in very dark regions or regions with little event activity, so complementary observations are retained rather than assuming complete radiometric recovery.

\subsection{Luminance--Chrominance-Decoupled Gaussian Mapping}
\label{sec:method_mapping}

\subsubsection{Decoupled observation supervision}
Given the reconstructed luminance $\hat L_k$, we decouple luminance supervision from RGB chrominance supervision while retaining the standard RGB Gaussian representation.
Rendered and observed RGB values are converted into luminance and chrominance through a fixed RGB-to-YUV transform:
\begin{equation}
 \mathbf A_{\mathrm{YUV}}=
 \begin{bmatrix}
 0.299&0.587&0.114\\
 -0.14713&-0.28886&0.436\\
 0.615&-0.51499&-0.10001
 \end{bmatrix}.
 \label{eq:method_yuv_transform}
\end{equation}
Applying this matrix to $\bar{\mathbf C}_k$ and $\mathbf C_k$ gives rendered channels $(\bar Y_k,\bar U_k,\bar V_k)$ and observed channels $(Y_k,U_k,V_k)$, respectively.
The luminance target is $\hat L_k$, not the degraded RGB luminance $Y_k$; the original RGB observation remains the source of $U_k$ and $V_k$.

For $q\in\{\mathrm{map},\mathrm{trk}\}$ and a mask or weight image $W$, we define the shared observation-loss form
\begin{equation}
 \begin{aligned}
 \mathcal L_{\mathrm{obs}}^{q}(\mathcal G_s,\mathbf T_k;W)
 ={}&\lambda_Y^{q}\|\bar Y_k-\hat L_k\|_{1,W}\\
 &+\frac{\lambda_{UV}^{q}}{2}
 \bigl(\|\bar U_k-U_k\|_{1,W}\\
 &\qquad +\|\bar V_k-V_k\|_{1,W}\bigr)\\
 &+\lambda_D^{q}\|\bar D_k-D_k\|_{1,W},
 \end{aligned}
 \label{eq:method_observation_loss}
\end{equation}
where $\|\cdot\|_{1,W}$ denotes the weighted mean absolute
residual over valid pixels.
The superscript $q$ selects separate mapping or tracking weights for the same residual definitions.
With the estimated camera pose fixed, mapping minimizes the following objective, which adds luminance structural similarity and Gaussian scale regularization:
\begin{equation}
 \begin{aligned}
 \mathcal L_{\mathrm{map}}(\mathcal G_s,\mathbf T_k)
 ={}&\mathcal L_{\mathrm{obs}}^{\mathrm{map}}(\mathcal G_s,\mathbf T_k;M_k)\\
 &+\lambda_{\mathrm{ssim}}
 \big[1-\operatorname{SSIM}(\bar Y_k,\hat L_k)\big]\\
 &+\lambda_{\mathrm{iso}}\mathcal L_{\mathrm{iso}}(\mathcal G_s),
 \end{aligned}
 \label{eq:method_mapping_loss}
\end{equation}
where $\mathcal L_{\mathrm{iso}}$ is the scale-isotropy regularizer of the submap backend~\cite{loopsplat}.
Luminance reconstruction thus supplies structural appearance, RGB supplies chrominance, and depth supplies metric geometry.
The Gaussian representation and RGB renderer remain unchanged; the decoupling acts on the sources of supervision.
It reduces reliance on corrupted RGB intensity without assuming that chrominance itself is immune to blur or low-light noise.

\subsubsection{Submap optimization and Gaussian insertion}
We follow a submap-based organization~\cite{loopsplat} and optimize Gaussian centers, rotations, scales, opacities, and colors using the current frame and sampled submap keyframes.
Camera poses and both learned frontends are held fixed during these map updates.
New Gaussians are initialized by back-projecting valid metric depth into the world frame, $\boldsymbol\mu=\mathbf T_k\pi^{-1}(\mathbf u,D_k(\mathbf u))$.
Valid far-range depths are retained rather than clamped to a multiple of the frame's median depth.

For later frames, insertion is triggered by insufficient accumulated opacity or a depth discrepancy:
\begin{equation}
 M_{\mathrm{seed}}=M_k\cap
 \left(\{\bar A_k<\alpha_{\mathrm{th}}\}
 \cup\{|D_k-\bar D_k|>\delta_D\}\right).
 \label{eq:method_gaussian_insertion}
\end{equation}
The depth test is symmetric, allowing insertion when rendered geometry is either too near or too far from the observation.
These depth-based map-maintenance choices are separate from event-guided appearance supervision.
The insertion step complements the continuous Gaussian optimization in Eq.~\eqref{eq:method_mapping_loss}.

\subsection{Event-Guided Learned Tracking and Gaussian Pose Refinement}
\label{sec:method_tracking}

Tracking combines learned cross-view motion estimation with pixel-level refinement against the active Gaussian submap.
The foundation model-based tracking network is adapted to motion-blurred observations through event-guided training, while differentiable Gaussian rendering subsequently enforces consistency between the estimated pose and the accumulated map.
Offline learning optimizes the network parameters; online tracking uses the trained network and optimizes only the camera pose.

\begin{figure}
    \centering
    \includegraphics[
        width=0.92\columnwidth,
        height=1.10\columnwidth
    ]{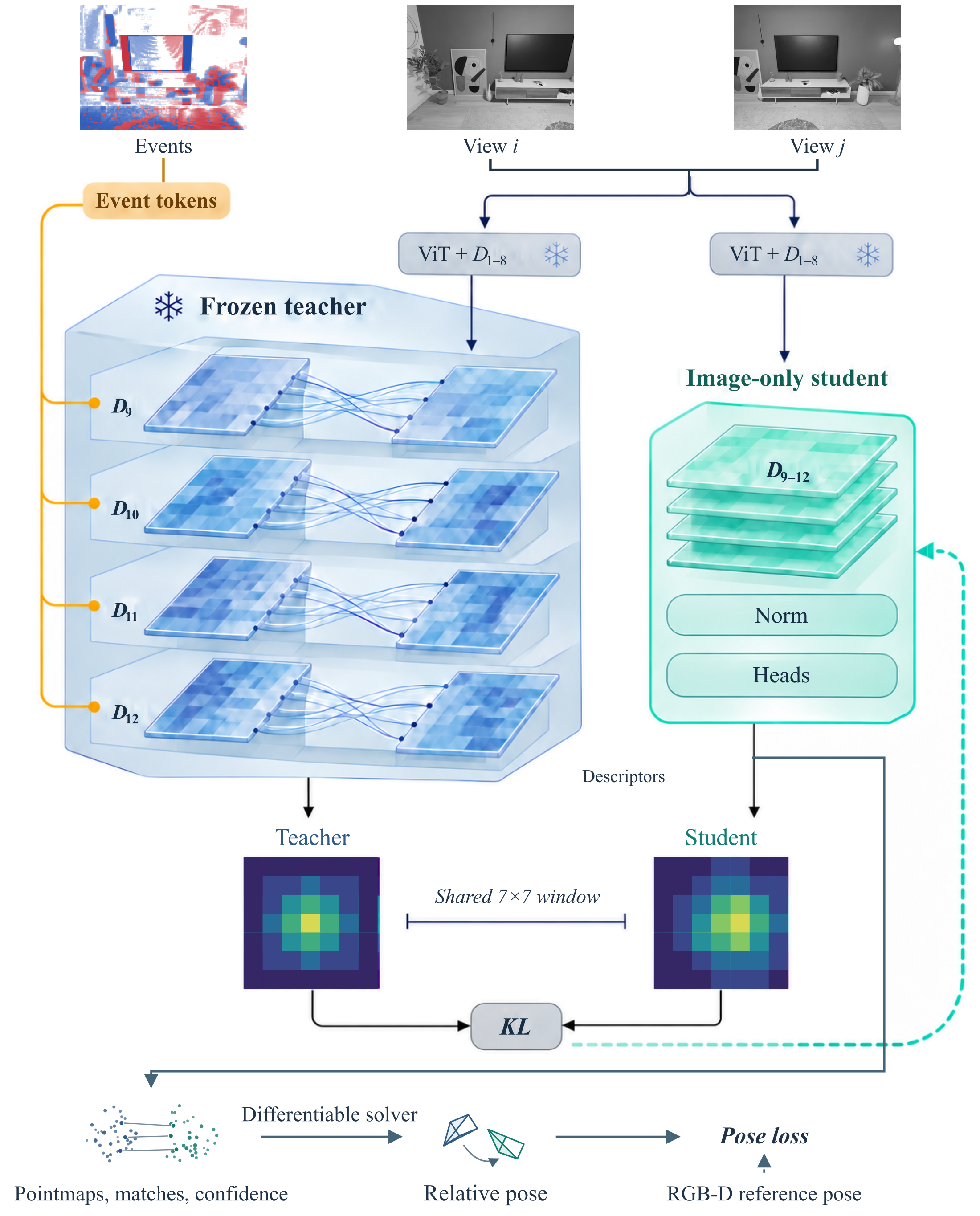}
    \caption{Event-guided distillation for adapting the foundation model-based tracking network to motion-blurred observations.}
    \label{fig:mast3r_training}
\end{figure}

\subsubsection{Tracking-network backbone and predictions}
Our tracking frontend follows the learned-prediction and geometric-estimation design of MASt3R-SLAM~\cite{mast3rslam}, with MASt3R~\cite{mast3r} as its network backbone.
The backbone has shared-weight Siamese ViT encoders and two transformer decoders coupled by cross-attention.
The current visual input $\mathbf I_k$ is paired with a reference-keyframe input $\mathbf I_i$, with the current view placed first:
\begin{equation}
 \begin{aligned}
 \mathbf H_v&=\operatorname{Enc}(\mathbf I_v),\quad v\in\{k,i\},\\
 (\mathbf H_k',\mathbf H_i')&=\operatorname{Dec}(\mathbf H_k,\mathbf H_i),\\
 (\mathbf X_{v|k},\boldsymbol\gamma_{v|k})
 &=\operatorname{Head}_{\mathrm{3D}}^v([\mathbf H_v,\mathbf H_v']),\\
 (\mathbf F_{v|k},\mathbf q_{v|k})
 &=\operatorname{Head}_{\mathrm{match}}^v([\mathbf H_v,\mathbf H_v']).
 \end{aligned}
 \label{eq:method_tracking_backbone}
\end{equation}
Here $[\cdot,\cdot]$ denotes feature concatenation.
The network predicts pointmaps $\mathbf X_{v|k}$, geometric confidence $\boldsymbol\gamma_{v|k}$, matching descriptors $\mathbf F_{v|k}$, and matching confidence $\mathbf q_{v|k}$.
Both pointmaps are expressed in camera $k$'s coordinate system; the two confidence types serve geometry prediction and correspondence reliability, respectively.
These are intermediate predictions for geometric pose estimation, not a directly regressed pose matrix.
Building on this backbone, we introduce event-guided training for motion-blurred observations and couple the resulting pose estimates with pixel-level Gaussian refinement.

\subsubsection{Event-guided training for motion-blurred observations}
MASt3R-SLAM uses an off-the-shelf two-view geometric
prior~\cite{mast3rslam}. We adapt the foundation model-based
tracking network to motion-blurred observations through offline
event-guided distillation. As shown in Fig.~\ref{fig:mast3r_training},
the teacher and student receive the same image pair. The teacher
also receives event tokens. Its correspondence probabilities
within a shared $7\times7$ window supervise the matching
distribution of the image-only student $\mathcal{N}_\eta$.

During training, a differentiable geometric solver estimates the
relative pose from the student's predicted pointmaps and
correspondences. The pose loss compares this estimate with a
relative-pose pseudo-label derived from RGB-D observations.
Its gradients pass through the solver to the trainable student
layers. The full training objective is
\begin{equation}
\begin{aligned}
\mathcal{L}_{\mathrm{student}} ={}&
\mathcal{L}_{\mathrm{geo}}
+ 0.10\bigl(\mathcal{L}_{\mathrm{match}}
+ \mathcal{L}_{\mathrm{pose}}
+ \mathcal{L}_{\mathrm{mono}}\bigr) \\
&+ 0.01\bigl(\mathcal{L}_{\mathrm{conf}}
+ \mathcal{L}_{\mathrm{desc}}\bigr)
+ 0.10\,\mathcal{L}_{\mathrm{KD}} .
\end{aligned}
\end{equation}
Here, $\mathcal{L}_{\mathrm{geo}}$ and
$\mathcal{L}_{\mathrm{mono}}$ supervise two-view geometry
and monocular keyframe depth, respectively.
$\mathcal{L}_{\mathrm{match}}$ supervises descriptor matching.
$\mathcal{L}_{\mathrm{conf}}$ and $\mathcal{L}_{\mathrm{desc}}$
regularize confidence and descriptors against frozen reference
predictions. $\mathcal{L}_{\mathrm{KD}}$ is
$D_{\mathrm{KL}}(p_{\mathrm{teacher}}\|p_{\mathrm{student}})$
over the shared valid queries.

We train the student for four epochs using AdamW, with a learning
rate of $1\times10^{-5}$, a weight decay of $0.05$, and an effective
batch size of four image pairs. The matching distributions use a
temperature of $0.07$, and the gradient norm is clipped to $1.0$.
The teacher, previously adapted using paired images and
events, remains fixed during student training, and the student
checkpoint is selected on the inner validation set.

During online SLAM, $F_\theta$ supplies structural luminance and
$\mathcal{N}_\eta$ supplies cross-view predictions. Both networks
remain frozen during pose and map optimization.

\subsubsection{Pointmap matching and geometric motion estimation}
We describe the inherited frontend using MASt3R-SLAM's pointmap association~\cite{mast3rslam}.
Let $\psi(\mathbf x)=\mathbf x/\|\mathbf x\|_2$.
For a keyframe pixel $\mathbf v$, an initial current-frame correspondence is obtained by iterative projection:
\begin{equation}
 \begin{aligned}
 \mathbf u^\star(\mathbf v)
 =\arg\min_{\mathbf u}\big\|
 &\psi(\mathbf X_{k|k}(\mathbf u))\\
 &-\psi(\mathbf X_{i|k}(\mathbf v))\big\|_2^2.
 \end{aligned}
 \label{eq:method_pointmap_matching}
\end{equation}
Local descriptor matching refines these locations, and inconsistent or low-confidence pairs are rejected, giving $\mathcal M_{ki}$.

Let $\widetilde{\mathbf X}_{i|i}$ denote the reference-keyframe pointmap and $\mathbf S_{ik}$ a similarity transform from the current camera to the reference camera.
The uncalibrated formulation of MASt3R-SLAM uses directional
and weak distance residuals~\cite{mast3rslam}.
\begin{equation}
 \begin{aligned}
 \mathbf x_{\mathbf u}(\mathbf S)&=\mathbf S\mathbf X_{k|k}(\mathbf u),\\
 \mathbf r^\psi_{\mathbf u\mathbf v}(\mathbf S)
 &=\psi(\widetilde{\mathbf X}_{i|i}(\mathbf v))
 -\psi(\mathbf x_{\mathbf u}(\mathbf S)),\\
 r^\ell_{\mathbf u\mathbf v}(\mathbf S)
 &=\|\widetilde{\mathbf X}_{i|i}(\mathbf v)\|_2
 -\|\mathbf x_{\mathbf u}(\mathbf S)\|_2.
 \end{aligned}
 \label{eq:method_frontend_geometric_residuals}
\end{equation}
Its geometric objective can be written as
\begin{equation}
 \begin{aligned}
 \mathcal L_{\mathrm{front}}(\mathbf S)
 ={}&\sum_{(\mathbf u,\mathbf v)\in\mathcal M_{ki}}
 \rho\!\left(\frac{\|\mathbf r^\psi_{\mathbf u\mathbf v}(\mathbf S)\|_2}
 {w^\psi_{\mathbf u\mathbf v}}\right)\\
 &+\lambda_\ell\sum_{(\mathbf u,\mathbf v)\in\mathcal M_{ki}}
 \rho\!\left(\frac{|r^\ell_{\mathbf u\mathbf v}(\mathbf S)|}
 {w^\ell_{\mathbf u\mathbf v}}\right),\\
 \widehat{\mathbf S}_{ik}
 &=\arg\min_{\mathbf S\in\mathrm{Sim}(3)}\mathcal L_{\mathrm{front}}(\mathbf S),
 \end{aligned}
 \label{eq:method_frontend_geometric_loss}
\end{equation}
where $\rho$ is a Huber penalty and $w^\psi,w^\ell$ incorporate correspondence confidence and residual-noise scaling.
Gauss--Newton with iteratively reweighted least squares solves this pose problem; the weak distance term complements the directional constraints.

Write the relative similarity estimate as
$\widehat{\mathbf S}_{ik}=(s\mathbf R,\mathbf t)$, where
$\mathbf t$ is expressed in the scale of the reference-frame
prediction. We estimate a metric scale factor $\alpha$ as the
median ratio of measured RGB-D depth to the frontend's predicted
depth at valid pixels in the same reference frame. The metric
current-to-reference transform is then
$\widehat{\mathbf T}_{ik}=(\mathbf R,\alpha\mathbf t)
\in\mathrm{SE}(3)$. Composing it with the reference camera-to-world
pose gives the current pose initialization
\begin{equation}
  \mathbf T_k^{(0)}=\mathbf T_i\widehat{\mathbf T}_{ik}.
  \label{eq:method_learned_initialization}
\end{equation}
We use this pose to initialize the Gaussian pose refinement below.

\subsubsection{Pixel-level Gaussian pose refinement}
Starting from $\mathbf T_k^{(0)}$, we parameterize a local six-degree-of-freedom correction by $\delta\boldsymbol\xi\in\mathbb R^6$:
\begin{equation}
 \mathbf T_k(\delta\boldsymbol\xi)
 =\exp(\delta\boldsymbol\xi^\wedge)\mathbf T_k^{(0)}.
 \label{eq:method_tracking_pose_increment}
\end{equation}
At each candidate pose, the fixed submap $\mathcal G_s$ is rendered using Eq.~\eqref{eq:method_render}.
The rendered RGB channels are converted to $(\bar Y_k,\bar U_k,\bar V_k)$ using the same transform as in Sec.~\ref{sec:method_mapping}.
We form pixel-level residuals between these renderings and the current observations:
\begin{equation}
 \begin{aligned}
 r_{Y,k}(\mathbf u;\mathbf T)&=\bar Y_k(\mathbf u;\mathbf T)-\hat L_k(\mathbf u),\\
 \mathbf r_{UV,k}(\mathbf u;\mathbf T)&=
 \begin{bmatrix}
 \bar U_k(\mathbf u;\mathbf T)-U_k(\mathbf u)\\
 \bar V_k(\mathbf u;\mathbf T)-V_k(\mathbf u)
 \end{bmatrix},\\
 r_{D,k}(\mathbf u;\mathbf T)&=\bar D_k(\mathbf u;\mathbf T)-D_k(\mathbf u).
 \end{aligned}
 \label{eq:method_tracking_pixel_residuals}
\end{equation}
All rendered quantities depend on the candidate pose, whereas the observation targets remain fixed.
Following the shared observation loss in
Eq.~\eqref{eq:method_observation_loss}, we write the Gaussian
tracking objective as
\begin{equation}
 \begin{aligned}
 \mathcal L_{\mathrm{track}}(\mathbf T)
 ={}&\frac{1}{Z_k(\mathbf T)}
 \sum_{\mathbf u\in\Omega} W_k(\mathbf u;\mathbf T)\\
 &\quad\times\Big[
 \lambda_Y^{\mathrm{trk}}|r_{Y,k}(\mathbf u;\mathbf T)|\\
 &\qquad+\frac{\lambda_{UV}^{\mathrm{trk}}}{2}
 \|\mathbf r_{UV,k}(\mathbf u;\mathbf T)\|_1\\
 &\qquad+\lambda_D^{\mathrm{trk}}|r_{D,k}(\mathbf u;\mathbf T)|
 \Big],
 \end{aligned}
 \label{eq:method_tracking_pixel_loss}
\end{equation}
where $Z_k(\mathbf T)=\sum_{\mathbf u\in\Omega}
W_k(\mathbf u;\mathbf T)$ is the sum of the pixel weights.
The weight $W_k(\mathbf u;\mathbf T)=M_k(\mathbf u)\bar A_k(\mathbf u;\mathbf T)^3$ combines valid depth with rendered opacity, suppressing poorly supported map regions.
Reconstructed luminance supplies the structural appearance target, metric depth constrains geometric alignment, and RGB contributes chrominance through separately weighted $U,V$ residuals rather than supplying the luminance target.

We optionally include time-surface (TS) alignment in camera pose
optimization. Let $S_i$ and $S_k$ denote the reference and current
time surfaces. Reference depth and a candidate pose $\mathbf T$
project a reference pixel $\mathbf u$ to
$w(\mathbf u;\mathbf T)$ in the current frame. We define
\begin{equation}
\begin{aligned}
r_{\mathrm{TS}}(\mathbf u;\mathbf T)
&=S_k\bigl(w(\mathbf u;\mathbf T)\bigr)-S_i(\mathbf u),\\
\mathcal L_{\mathrm{TS}}(\mathbf T)
&=\sum_{\mathbf u\in\Omega_{\mathrm{TS}}}
\rho_{\mathrm{TS}}\!\left(r_{\mathrm{TS}}(\mathbf u;\mathbf T)\right),
\end{aligned}
\end{equation}
where $\Omega_{\mathrm{TS}}$ contains pixels with valid depth
and in-bounds projections, and $\rho_{\mathrm{TS}}$ is a robust
penalty. The combined pose objective is
\begin{equation}
\mathcal L_{\mathrm{pose}}(\mathbf T)
=\mathcal L_{\mathrm{track}}(\mathbf T)
+\lambda_{\mathrm{TS}}\mathcal L_{\mathrm{TS}}(\mathbf T),
\label{eq:method_pose_with_ts}
\end{equation}
with $\lambda_{\mathrm{TS}}=0$ disabling the TS term.
Starting from $\delta\boldsymbol\xi=\mathbf 0$, we solve
\begin{equation}
\begin{aligned}
\delta\boldsymbol\xi_k^\star
&=\arg\min_{\delta\boldsymbol\xi}
\mathcal L_{\mathrm{pose}}\!\left(
\exp(\delta\boldsymbol\xi^\wedge)\mathbf T_k^{(0)}\right),\\
\mathbf T_k^\star
&=\exp\!\left((\delta\boldsymbol\xi_k^\star)^\wedge\right)
\mathbf T_k^{(0)}.
\end{aligned}
\label{eq:method_map_tracking}
\end{equation}

\subsection{Multi-Submap Optimization and Loop Closure}
\label{sec:method_global}

\subsubsection{Multi-submap organization}
Following the submap-based organization of LoopSplat~\cite{loopsplat}, we maintain a collection of Gaussian submaps $\{\mathcal G_s\}$ rather than a single continuously growing local optimization problem.
Each submap has an anchor frame $a_s$ and stored keyframes $\mathcal K_s$ whose observations are retained for later refinement.
Online pose refinement and Gaussian updates operate on the active submap, while previously constructed submaps remain available for global correction.
Their frame poses participate in a shared frame-level graph, allowing corrections to differ between keyframes within the same submap.
Our global procedure couples this graph to loop re-search and internal Gaussian refinement, rather than reducing every submap correction to one anchor transform.

\subsubsection{Incremental frame-level pose graph}
Local tracking errors accumulate over long sequences and may also be absorbed into the Gaussian submaps.
We maintain a pose graph whose nodes are frame poses and whose edges comprise sequential odometry, multi-baseline constraints, and loop closures:
$\mathcal E=\mathcal E_{\mathrm{odo}}\cup\mathcal E_{\mathrm{mb}}\cup\mathcal E_{\mathrm{lc}}$.
Sequential edges connect adjacent frames.
Multi-baseline edges connect the current frame to earlier frames at different temporal offsets, providing constraints beyond a single frame interval when sufficient overlap is available.
Loop candidates are generated from spatial proximity and viewing-direction agreement between temporally separated frames, then verified by direct registration and photometric/depth consistency.

\begin{figure}[t]
    \centering
    \includegraphics[width=\columnwidth]
    {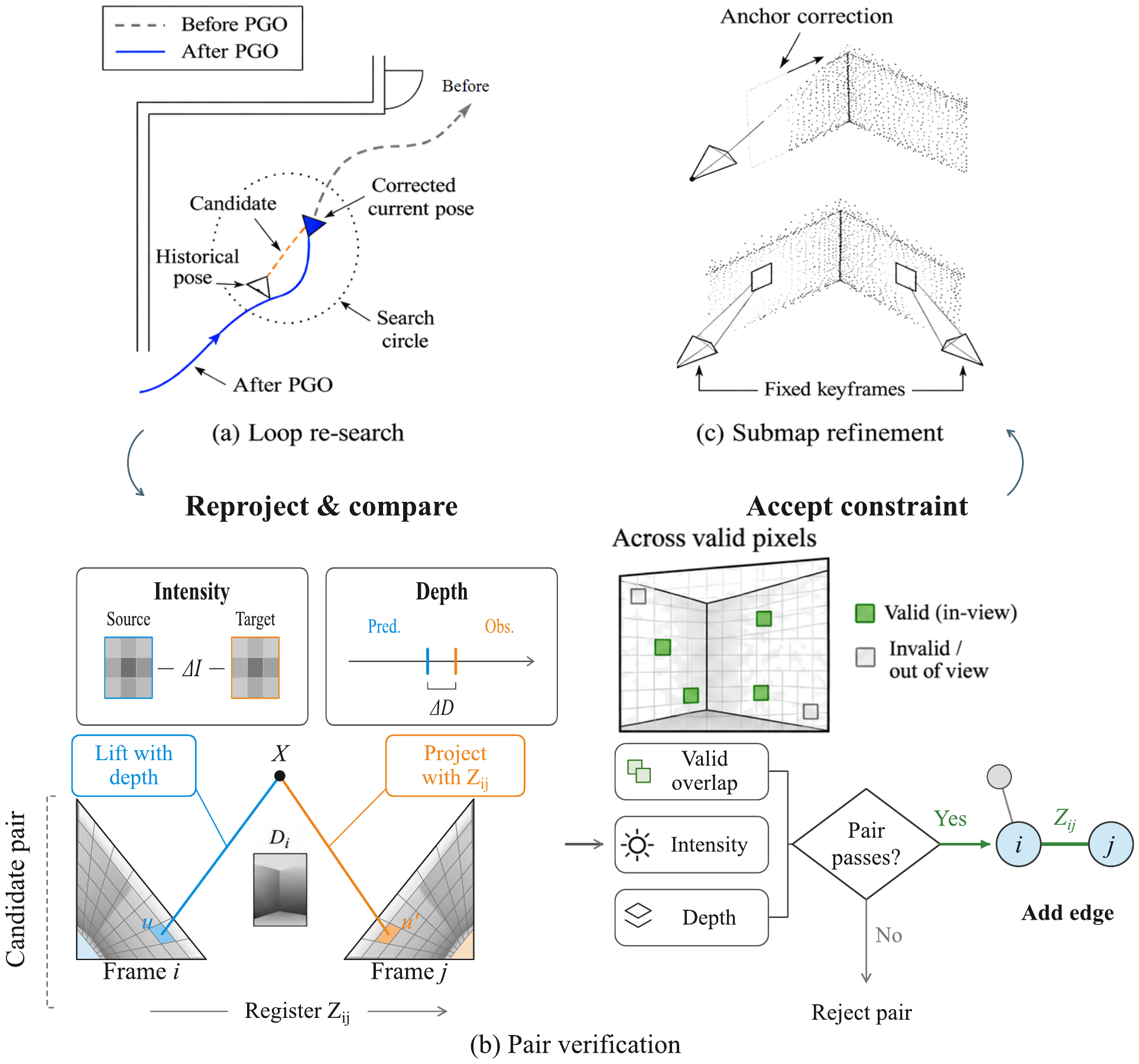}
    \caption{Global trajectory correction and Gaussian submap
refinement. Corrected trajectories guide loop re-search,
and verified frame pairs provide pose-graph constraints.
After the final graph solve, submaps are aligned and refined
using fixed, corrected keyframe poses.}
    \label{fig:global_optimization}
\end{figure}

Figure~\ref{fig:global_optimization} illustrates the coupling
between frame-level trajectory correction and Gaussian
submap refinement.

An accepted relative measurement $\mathbf Z_{ij}$ maps points from camera $i$ to camera $j$.
With the first pose fixed to remove gauge freedom, graph optimization minimizes
\begin{equation}
 \begin{aligned}
 \min_{\{\mathbf T_k\}}\quad&
 \sum_{(i,j)\in\mathcal E}
 \mathbf e_{ij}^{\top}\boldsymbol\Omega_{ij}\mathbf e_{ij},\\
 \mathbf e_{ij}={}&\operatorname{Log}\!\left(
 \mathbf Z_{ij}^{-1}\mathbf T_j^{-1}\mathbf T_i\right),
 \end{aligned}
 \label{eq:method_pose_graph}
\end{equation}
where $\operatorname{Log}$ returns the six-dimensional pose residual and $\boldsymbol\Omega_{ij}$ is its information matrix.
The confidence of an accepted edge is modulated by visible overlap $o_{ij}$, median absolute photometric residual $r_{ij}$, and depth discrepancy $d_{ij}$:
\begin{equation}
 w_{ij}=\operatorname{clip}\!\left[
 o_{ij}\left(1-\frac{r_{ij}}{r_{\max}}\right)
 \left(1-\frac{d_{ij}}{d_{\max}}\right),
 w_{\min},1\right].
 \label{eq:method_edge_confidence}
\end{equation}
This confidence scales the edge contribution through $\boldsymbol\Omega_{ij}$.
Pairs that fail the overlap or residual checks are rejected before weighting; the lower bound does not preserve invalid loop constraints.

\subsubsection{Corrected-trajectory loop re-search}
Trajectory-based loop retrieval is coupled to the accuracy of the current poses: drift may move genuinely revisited locations outside the candidate search region.
We therefore perform pose-graph optimization at fixed frame intervals and re-search loop candidates using the corrected trajectory.
Each newly proposed pair is re-registered and revalidated using its observations before a relative measurement is added to the graph.
The corrected poses guide candidate generation and registration initialization; they are not treated as independent loop measurements.
The expanded graph is then available for subsequent optimization.
This optimize--re-search--validate cycle can recover long-range constraints missed under an earlier, less accurate trajectory.
At sequence completion, a final graph solve uses the accumulated constraint set.

\begin{figure*}[!t]
    \centering
    \includegraphics[width=\textwidth]{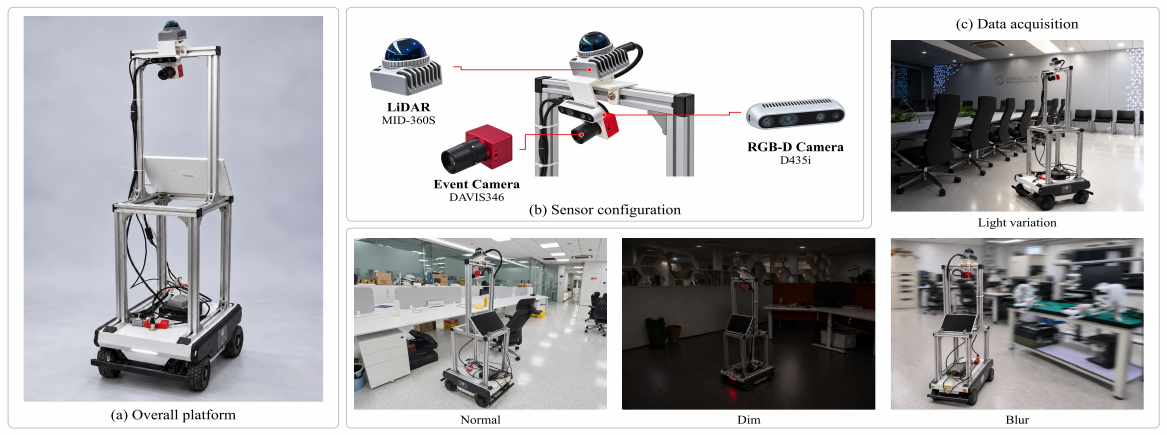}
    \caption{Real-world data acquisition. (a) Robotic platform.
    (b) Sensor configuration. (c) Representative indoor acquisition
    conditions.}
    \label{fig:robot_platform}
\end{figure*}

\subsubsection{Pose-guided Gaussian submap refinement}
Let $\mathbf T_k^-$ and $\mathbf T_k^+$ be the poses before and after graph correction.
We first correct submap placement using
\begin{equation}
 \begin{aligned}
 \Delta\mathbf T_s&=\mathbf T_{a_s}^+(\mathbf T_{a_s}^-)^{-1},\\
 \boldsymbol\mu_n^{(0)}&=\Delta\mathbf R_s\boldsymbol\mu_n^-+\Delta\mathbf t_s,\\
 \mathbf R_n^{(0)}&=\Delta\mathbf R_s\mathbf R_n^-.
 \end{aligned}
 \label{eq:method_rigid_submap_correction}
\end{equation}
This rigid update leaves the submap's internal relative geometry unchanged.
It cannot undo deformation produced when different frames within the same submap were previously integrated at inconsistent poses.
We therefore retain the corrected pose of every frame, rather than replacing all frame corrections with a single anchor transform.

For the stored keyframes $\mathcal K_s$ of each submap, we rebuild the rendering cameras using the corrected poses and solve
\begin{equation}
 \mathcal G_s^\star
 =\arg\min_{\mathcal G_s}
 \sum_{k\in\mathcal K_s}
 \mathcal L_{\mathrm{map}}(\mathcal G_s,\mathbf T_k^+),
 \label{eq:method_submap_refinement}
\end{equation}
initialized from the rigidly corrected Gaussians.
The frame poses and observations remain fixed, while Gaussian centers, rotations, scales, opacities, and colors are re-optimized.
This subsequent refinement pass lets trajectory correction affect local map structure and appearance, not only submap placement.
The coupling is therefore staged: the online system maintains poses and submaps, while this final refinement pass propagates sequence-level trajectory correction into the internal Gaussian parameters with the corrected poses fixed.

\section{Experiments}
\setcounter{dbltopnumber}{1}
\label{sec:experiments}

We evaluate EventGS-SLAM on motion-blurred Replica sequences, DEV-Indoors, and our self-collected event-camera sequences.
The public benchmarks assess camera tracking, appearance
reconstruction, and geometric reconstruction.
The self-collected sequences evaluate tracking under real
visual degradations and provide qualitative reconstruction
comparisons.
We report tracking and mapping separately. We further ablate individual system components and analyze submap granularity under fixed estimated camera poses.

\subsection{Experimental Setup}
\label{sec:exp_setup}

\subsubsection{Datasets}
\textbf{Replica.}
Replica~\cite{replica} provides reconstructed indoor scene assets from which RGB-D observations can be rendered.
We evaluate its motion-blurred variant, termed \emph{Blur Replica}, on Office0--Office4 and Room0--Room2.
These eight scenes provide a controlled setting for assessing tracking and reconstruction when frame-based appearance is corrupted by camera motion.

\textbf{DEV-Indoors.}
DEV-Indoors~\cite{enslam} is a synthetic event--RGB-D benchmark containing Room, Apartment, and Workshop scenes under normal, motion-blurred, and dark conditions.
Its nine sequences allow blur robustness and low-illumination robustness to be examined separately.
The tables abbreviate the scene names as Rm, Apt, and Wkp and the conditions as norm, blur, and dark.
For the main DEV-Indoors experiments, both the luminance
reconstruction network and the tracking network follow a
leave-one-environment-out protocol. For each test environment,
the two networks are adapted separately on training subsets
from the other two environments. Each network's checkpoint
is selected on a separate validation subset from those
training environments. The test environment is excluded
from both adaptation and checkpoint selection. The normal,
motion-blurred, and dark variants of the same trajectory
are always assigned to the same split. Both networks remain
frozen throughout SLAM evaluation.

\textbf{Self-collected sequences.}
Fig.~\ref{fig:robot_platform} shows the mobile platform, its sensor
configuration, and representative indoor acquisition conditions.
The platform carries a DAVIS346 event camera, an Intel RealSense D435i
RGB-D camera, and a Livox MID-360 LiDAR.
The evaluation set comprises 11 sequences totaling 1288.4\,s, captured in
meeting rooms, a laboratory, connecting corridors, and an office area.
The sequences cover normal lighting, low illumination, illumination
transitions, motion blur, and low-texture regions.
Sequence statistics, reference trajectory estimation, and tracking
results are presented in Sec.~\ref{sec:exp_real}.
For evaluation on the self-collected sequences, we use existing
network weights for the learned components, without additional
training or fine-tuning on these sequences. During SLAM,
network weights remain fixed, while camera poses and
scene-specific Gaussian parameters are optimized.

\subsubsection{Comparisons}
We compare with iMAP~\cite{imap}, NICE-SLAM~\cite{niceslam}, Co-SLAM~\cite{coslam}, ESLAM~\cite{eslam}, MonoGS~\cite{monogs}, SplaTAM~\cite{splatam}, and LoopSplat~\cite{loopsplat} where results are available.
EN-SLAM~\cite{enslam} provides an event--RGB-D comparison, while MASt3R-SLAM~\cite{mast3rslam} provides a learned geometric tracking comparison.
The luminance-reconstruction network and event-guided tracking network in EventGS-SLAM remain fixed during online pose and Gaussian optimization.
The \emph{Ours} entries in the main tracking tables report the
full-sequence benchmark runs of EventGS-SLAM for each dataset.
In the result tables, a dash denotes an unavailable result.
Full-set averages are reported only for methods with numerical results on every sequence in that set.

\subsubsection{Evaluation metrics}
\textbf{Tracking.}
We report absolute trajectory error (ATE) RMSE in centimeters~\cite{tum-rgbd}.
For $N$ temporally associated camera positions $\mathbf p_k$ and reference positions $\mathbf p_k^{\mathrm{ref}}$, the error is
\begin{equation}
 \operatorname{ATE}=\left(\frac{1}{N}\sum_{k=1}^{N}
 \left\|\mathcal A(\mathbf p_k)-\mathbf p_k^{\mathrm{ref}}\right\|_2^2\right)^{1/2},
 \label{eq:exp_ate}
\end{equation}
where $\mathcal A$ is a single global alignment applied to the entire estimated trajectory.
For the real-world comparison, $\mathcal A(\mathbf p)=s\mathbf R\mathbf p+\mathbf t$ is a similarity transformation, and the reference is a FAST-LIO-estimated LiDAR--inertial trajectory.
Consequently, those results measure agreement with an estimated reference up to global scale, rather than absolute metric-scale accuracy against ground truth.

\textbf{Mapping.}
Appearance reconstruction is measured by PSNR, SSIM, and LPIPS; higher PSNR and SSIM and lower LPIPS indicate better agreement with the reference images.
For the local blurred-image evaluation, the reference images are the corresponding sharp observations. For the local dark-sequence evaluation, the reference images
are the corresponding low-light observations.
Geometric reconstruction is assessed using accuracy (predicted-to-reference surface distance), completion (reference-to-predicted distance), completion ratio, and rendered depth L1 error.
Distance errors are reported in centimeters and completion ratio in percent.
For the submap granularity experiment, we separately evaluate
mapping views used for Gaussian fitting and held-out views
excluded from fitting. Each 120-frame window contains
20 mapping views and 20 interleaved held-out views.

For DEV-Indoors, we evaluate geometric reconstruction
against reference point clouds fused from depth observations.

\input{tex/00_blur_replica_ate}
\input{tex/01_dev_indoors_ate}

\subsection{Tracking Performance}
\label{sec:exp_tracking}

\textbf{Blur Replica.}
Table~\ref{tab:blur_replica_ate} reports tracking results across
eight motion-blurred scenes. EventGS-SLAM achieves the lowest
ATE in each scene and an average ATE of 2.07\,cm, compared with
4.47\,cm for Co-SLAM and 4.54\,cm for MonoGS, the two baselines
with the lowest average errors.

The margin over the best-performing baseline varies across scenes.
It is largest on Office0, where EventGS-SLAM achieves 1.01\,cm
compared with 2.98\,cm for LoopSplat, and smallest on Room2,
where the corresponding errors are 2.26 and 2.52\,cm. Office2
has the highest ATE for EventGS-SLAM. Even on this sequence,
its error of 3.57\,cm is 20.5\% lower than the 4.49\,cm
achieved by Co-SLAM, the strongest baseline on Office2.

\begin{figure*}[t]
  \centering
  \includegraphics[width=\textwidth]{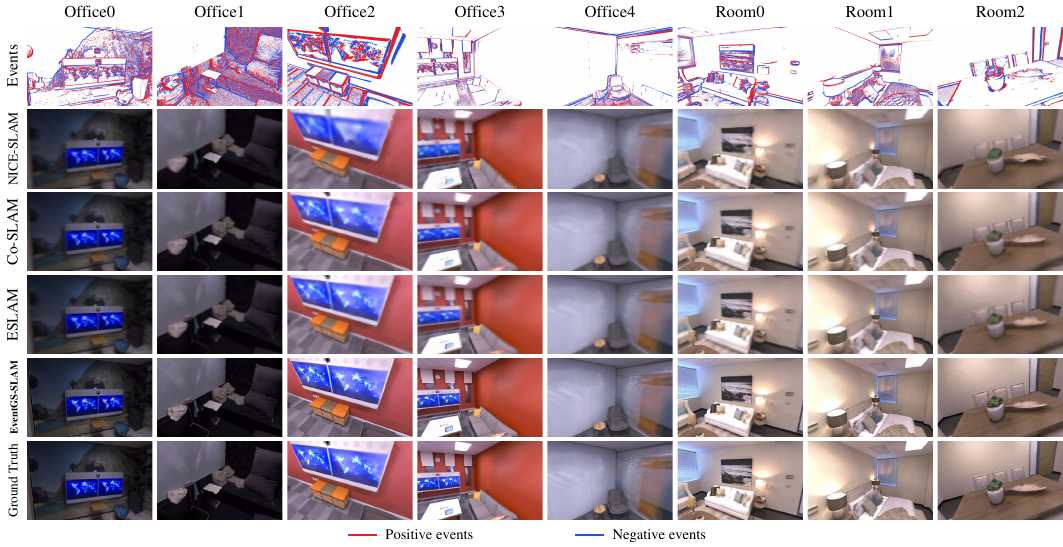}
  \caption{Qualitative appearance reconstruction on Blur Replica.
  Columns correspond to the eight evaluated scenes. From top to bottom,
  the rows show simulated events, rendered views from the compared
  methods, and ground-truth images. Red and blue indicate positive
  and negative events, respectively.}
  \label{fig:replica_rgb_details}
\end{figure*}
\textbf{DEV-Indoors.}
Table~\ref{tab:dev_ate} reports tracking results across nine
sequences covering three environments under normal illumination,
motion blur, and low illumination.
EventGS-SLAM achieves the lowest ATE among all listed methods
on every sequence, with errors ranging from 1.16 to 5.59\,cm.
The strongest competing method varies across environments:
LoopSplat achieves the lowest baseline ATE on the three Room
sequences, whereas EN-SLAM achieves the lowest baseline ATE
on all Apartment and Workshop sequences.
Under motion blur, EventGS-SLAM obtains ATE values of
3.59, 5.59, and 2.64\,cm on Room, Apartment, and Workshop,
respectively.
Compared with the strongest baseline on each sequence,
these correspond to reductions of 23.3\%, 36.3\%, and 64.8\%.

The results also reveal environment-dependent sensitivity
to visual degradation.
Motion blur increases the ATE of EventGS-SLAM relative
to normal illumination in all three environments, with
Apartment-Blur producing its largest error of 5.59\,cm.
Nevertheless, this remains below the 8.77\,cm achieved
by EN-SLAM and the 12.79\,cm achieved by ESLAM.
Under low illumination, EventGS-SLAM obtains ATE values of
1.19, 3.00, and 1.16\,cm on Room, Apartment, and Workshop,
respectively.
Relative to the corresponding normal sequences, the error
decreases in Room, increases in Apartment, and remains
unchanged at the reported precision in Workshop.
Thus, the results show consistently lower trajectory errors
than the listed baselines, while the effect of low illumination
varies across environments.

\subsection{Mapping Performance}
\label{sec:exp_mapping}

\subsubsection{Appearance reconstruction}
\mbox{}\\
\begin{figure*}[t]
  \centering
  \includegraphics[
  width=\textwidth,
  height=0.35\textwidth
]{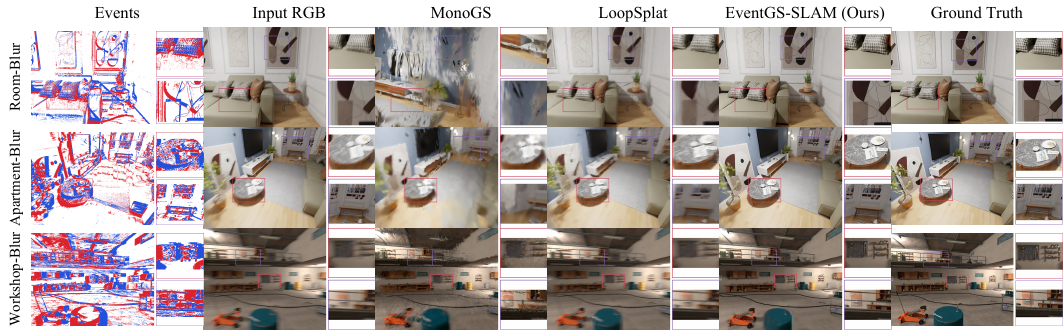}
  \caption{Qualitative appearance reconstruction on the three
  motion-blurred DEV-Indoors sequences. From top to bottom, the rows correspond to Room-Blur,
Apartment-Blur, and Workshop-Blur. The panels show
  blurred inputs, rendered views, sharp ground-truth images, and
  event visualizations. Insets highlight local details. Red and
  blue indicate positive and negative events, respectively.}
  \label{fig:dev_appearance}
\end{figure*}
\textbf{Blur Replica.}
Table~\ref{tab:blur_replica_render} reports appearance reconstruction
results on eight motion-blurred indoor scenes. EventGS-SLAM achieves
the best PSNR, SSIM, and LPIPS in every scene. Its average PSNR and
SSIM reach 30.79\,dB and 0.9165, compared with 27.15\,dB and 0.8370
for MonoGS, the strongest baseline on these two metrics. Its average
LPIPS is 0.2490, compared with 0.3960 for ESLAM, a reduction of
37.1\%.

\input{tex/02_blur_replica_mapping}

The PSNR margin over the strongest baseline in each scene ranges
from 1.30\,dB on Office4 to 4.85\,dB on Room2. Office4 illustrates
how the margin varies across metrics. Although the PSNR margin is
smallest in this scene, EventGS-SLAM achieves an SSIM of 0.8950,
compared with 0.8851 for MonoGS, and an LPIPS of 0.2340, compared
with 0.3534 for LoopSplat. The latter corresponds to a 33.8\%
reduction in perceptual distance to the reference.

Fig.~\ref{fig:replica_rgb_details} shows how these differences
appear in the rendered views. In Office2, EventGS-SLAM preserves
the divider between the two screens and the edges of the orange
cabinet below them. These boundaries are more diffuse in the
NICE-SLAM, Co-SLAM, and ESLAM renderings. In Room2, where the
PSNR margin is largest, the chair-back outlines and the rim of
the plant pot are better defined, and the wood grain on the
tabletop is more visible. Room1 provides another example. The
horizontal slats of the window blind are easier to distinguish,
and the boundaries between adjacent cushions on the bed are
clearer. The event visualization also shows contours around the
window and bedding in this view. Compared with the sharp
references, these examples illustrate the preservation of
large object boundaries as well as finer surface details.

\mbox{}\\
\textbf{DEV-Indoors.}
Table~\ref{tab:dev_appearance} compares appearance reconstruction
across three environments and three imaging conditions.
Under normal illumination, EventGS-SLAM achieves the highest
PSNR and SSIM and the lowest LPIPS in all three environments.
Under motion blur, it achieves the highest PSNR and lowest
LPIPS on all three sequences.
Its PSNR exceeds that of EN-SLAM, the strongest baseline
on this metric, by 2.84, 4.98, and 1.94\,dB on Room-Blur,
Apartment-Blur, and Workshop-Blur, respectively.
EventGS-SLAM also achieves the highest SSIM on Room-Blur
and Apartment-Blur.
On Workshop-Blur, however, its SSIM of 0.821 is below
the 0.848 of EN-SLAM and 0.846 of Co-SLAM, showing that
the gains in PSNR and LPIPS do not extend uniformly
to structural similarity.
The improvement on Apartment-Blur extends beyond PSNR.
Compared with LoopSplat, EventGS-SLAM increases SSIM
from 0.774 to 0.869 and reduces LPIPS from 0.352 to 0.224.
The agreement across these metrics supports improved
reconstruction of both image structure and perceptual detail
under motion blur.

\begin{figure*}[t]
    \centering
    \includegraphics[width=\textwidth]{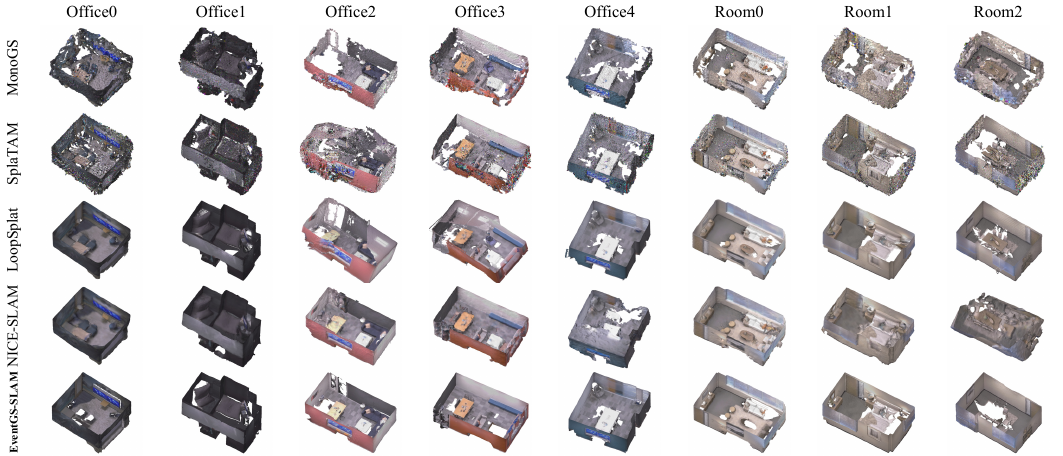}
    \caption{Textured mesh comparison on Blur Replica. Columns
    correspond to the eight evaluated scenes, and rows correspond
    to the compared methods.}
    \label{fig:mesh_replica_textured}
\end{figure*}

Fig.~\ref{fig:dev_appearance} shows where these improvements are
visible in the rendered views. In Room-Blur, the checked pattern
on the sofa cushions and the thin curves in the framed artwork
are more distinct in the EventGS-SLAM rendering than in the
LoopSplat rendering and more closely match the sharp reference.
In Apartment-Blur, the circular tabletop rim and the outlines of
objects on the table are more clearly defined. The narrow bench
and its legs beneath the rear window are also easier to distinguish.
The two insets show improvements in foreground detail and
background structure, consistent with the larger SSIM and LPIPS
gains on this sequence. In Workshop-Blur, the blurred input and
the LoopSplat rendering show horizontal smearing around the upper
railing and the wall-mounted tool board. EventGS-SLAM renders the
railing bars and the outlines of individual tools more distinctly,
although some fine details remain softer than in the reference.

\input{tex/03_dev_indoors_mapping}

Under low illumination, EventGS-SLAM achieves the highest
PSNR and SSIM on Room-Dark and Apartment-Dark.
LoopSplat retains an advantage in LPIPS across the dark
sequences and in all three metrics on Workshop-Dark.

\begin{figure*}[t]
  \centering
  \includegraphics[width=\textwidth]{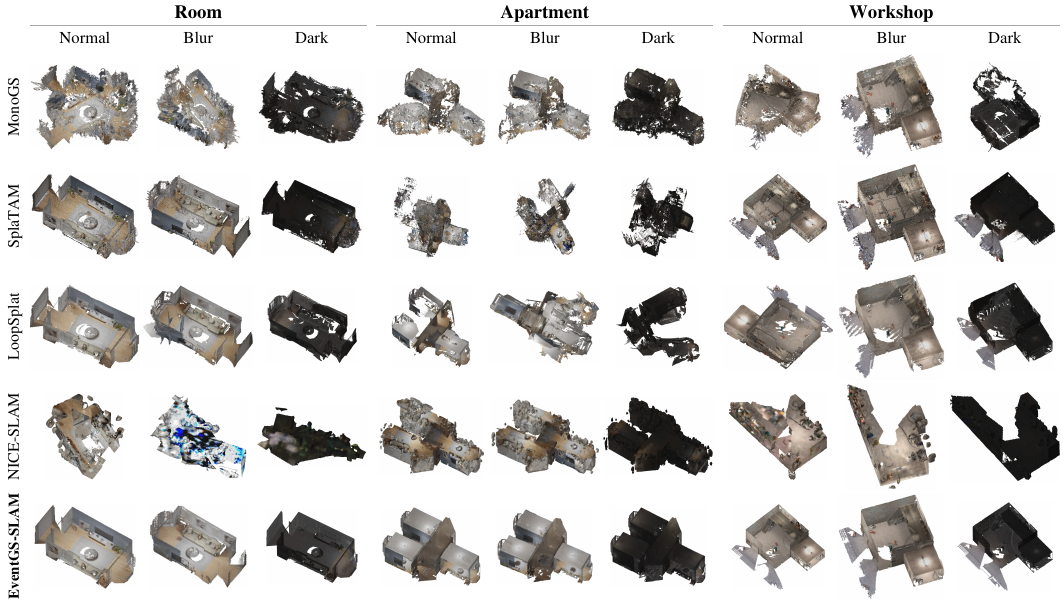}
  \caption{Textured mesh comparison on DEV-Indoors. Columns are
  grouped by scene, with normal illumination, motion blur, and
  low illumination shown from left to right within each group.
  Rows correspond to the compared methods.}
  \label{fig:mesh_dev_textured}
\end{figure*}

\subsubsection{Geometric reconstruction}
\mbox{}\\
\textbf{Blur Replica.}
Table~\ref{tab:blur_replica_geometry} complements the appearance
evaluation with surface and depth measurements. EventGS-SLAM
achieves the best average result on all four metrics across the
eight scenes. Its mean accuracy error is 3.21\,cm, compared with
7.06\,cm for MonoGS, the strongest baseline on this metric.
Relative to Co-SLAM, the strongest baseline on the other three
averaged metrics, EventGS-SLAM reduces the mean completion error
from 2.21 to 1.76\,cm and the mean rendered depth L1 error from
3.26 to 2.85\,cm, while increasing the mean completion ratio from
95.37\% to 96.13\%.

\input{tex/04_geo_replica}

The scene-level results show how surface accuracy, completeness,
and rendered depth can differ. On Room0, EventGS-SLAM achieves
the lowest accuracy error of 2.18\,cm, compared with 9.42\,cm
for Co-SLAM. Co-SLAM achieves a lower completion error
(1.74 versus 2.02\,cm) and a lower rendered depth L1 error
(2.86 versus 3.51\,cm), while the completion ratios are nearly
identical at 97.61\% and 97.59\%, respectively. In this scene,
the reconstructed surfaces from EventGS-SLAM lie closer to the
reference on average, while Co-SLAM achieves a smaller
reference-to-reconstruction distance and better depth agreement
in the evaluated views.

Fig.~\ref{fig:mesh_replica_textured} provides a qualitative
comparison of the reconstructed surfaces. In Office2, the
EventGS-SLAM mesh shows a more continuous floor around the
central furniture than the MonoGS and SplaTAM meshes, which
contain visible gaps or fragmented regions. Its completion error
is 1.41\,cm and its completion ratio is 98.35\%. In Office3,
the floor and wall surfaces around the orange table are more
continuous in the EventGS-SLAM mesh, while the LoopSplat mesh
shows a visible gap near the table. The corresponding completion
errors are 1.56 and 22.08\,cm, respectively. In Room2, EventGS-SLAM reconstructs clearly delineated
enclosing walls, with a completion ratio of 99.36\%.

\mbox{}\\
\textbf{DEV-Indoors.}
Table~\ref{tab:dev_geometry} summarizes geometric reconstruction
across nine sequences.
Among the listed results, EventGS-SLAM achieves the lowest
accuracy and completion errors on all nine sequences,
the highest completion ratio on eight, and the lowest
depth L1 error on six.
Across the nine sequences, its accuracy error remains
between 1.48 and 3.12\,cm, while completion ratios range
from 87.74\% to 98.74\%, indicating consistent surface
accuracy and coverage across the evaluated conditions.

\input{tex/05_geo_dev}

On Room-Blur, EventGS-SLAM achieves a completion error
of 2.32\,cm, compared with 9.45\,cm for LoopSplat,
while their completion ratios are 91.31\% and 93.07\%,
respectively.
This indicates closer average agreement with the reference
surface, although a slightly smaller fraction of that surface
falls within the completion threshold.

Fig.~\ref{fig:mesh_dev_textured} shows that EventGS-SLAM
preserves more continuous surfaces under visual degradations.
On Apartment-Blur, its completion ratio reaches 87.74\%,
compared with 8.24\% for MonoGS and 4.32\% for SplaTAM.
On Workshop-Blur, it reduces completion error from
5.11 to 2.43\,cm relative to LoopSplat and increases
completion ratio from 64.92\% to 92.03\%.
LoopSplat retains lower depth L1 errors on the Workshop sequences.

\setcounter{dbltopnumber}{2}

\subsection{Real-World Evaluation on Our Dataset}
\label{sec:exp_real}

\subsubsection{Acquisition conditions and reference trajectory}

\begin{figure*}[!t]
  \centering
  \includegraphics[width=\textwidth]{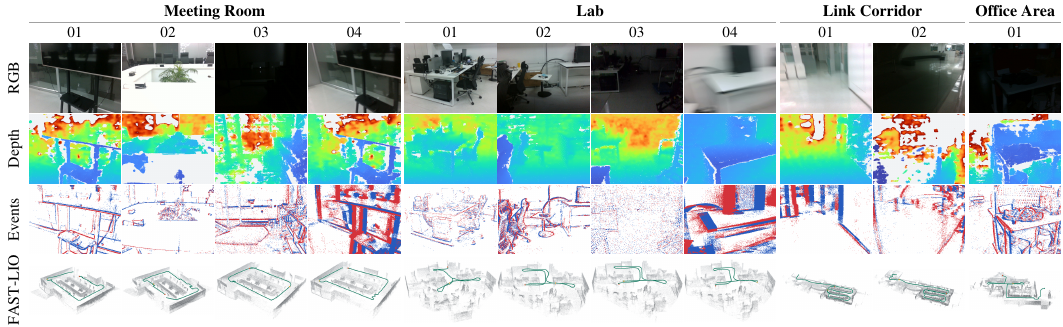}
  \caption{Overview of the eleven real-world sequences.
  Columns are grouped by acquisition environment. From top to bottom,
  the rows show representative RGB frames, corresponding depth images,
  events accumulated over 50\,ms, and FAST-LIO reference trajectories
  overlaid on the LiDAR maps.}
  \label{fig:real_dataset_overview}
\end{figure*}

We evaluate camera tracking on self-collected indoor sequences that
span several types of visual degradation.
Table~\ref{tab:eventgs_dataset} summarizes the 11 evaluated sequences,
whose durations range from 58.4 to 352.1\,s.
Fig.~\ref{fig:real_dataset_overview} shows representative RGB, depth,
and event observations, along with the FAST-LIO reference trajectory
for each sequence.
Meeting-room and laboratory sequences include controlled illumination
settings, dark observations, and illumination changes accompanied by
motion blur.
The connecting corridors additionally contain low-texture regions,
while the office-area sequence is captured under low illumination.
Return-to-origin annotations describe the acquisition trajectories
and do not denote successful loop detections.
\input{tex/06_overview_dataset}

EventGS-SLAM estimates camera motion from events and RGB-D observations;
the FAST-LIO trajectory is used only as an evaluation reference.
Because it is itself an odometry estimate, the comparison reflects the
accuracy of both the camera trajectory and the reference, particularly
on challenging corridor sequences.

\input{tex/07_real_ate}

\subsubsection{Tracking under real visual degradations}

Table~\ref{tab:real_ate_sim3} reports per-sequence ATE after Sim(3)
alignment to the FAST-LIO reference trajectories. EventGS-SLAM
achieves the lowest reported ATE on 10 of the 11 sequences.
Its mean ATE is 60.15\,cm, a reduction of 71.3\% relative to
MonoGS, the strongest baseline with results on all 11 sequences
(209.52\,cm). On Lab~01, MonoGS achieves 8.92\,cm compared with
22.96\,cm for EventGS-SLAM.

EventGS-SLAM achieves the lowest ATE on all four meeting-room
sequences, which cover different illumination and motion-blur
conditions (Table~\ref{tab:eventgs_dataset}). Its ATE ranges from
13.53 to 55.92\,cm. The lead is particularly pronounced on the
dark Meeting Room~03 sequence, where the ATE is 55.92\,cm compared
with 180.34\,cm for Co-SLAM, the strongest baseline on that sequence.
On the bright, motion-blurred Meeting Room~04 sequence, EventGS-SLAM
and MonoGS obtain similar errors of 18.65 and 19.21\,cm, respectively.
Thus, the meeting-room results show consistent rankings across
recordings, with the size of the advantage varying by sequence.

Both connecting-corridor sequences contain motion blur and
low-texture regions, and Link Corridor~02 also includes illumination
variation. EventGS-SLAM achieves 77.31\,cm on Link Corridor~01 and
113.90\,cm on Link Corridor~02, reducing ATE by 89.9\% and 78.3\%
relative to the strongest baseline on each sequence, respectively.
These are the largest reductions relative to the strongest
per-sequence baselines in the table. The corridor errors remain
higher than those on the meeting-room sequences, indicating that
these recordings remain challenging for EventGS-SLAM.

On the low-light Office Area~01 sequence, EventGS-SLAM achieves
an ATE of 230.77\,cm, slightly lower than MonoGS at 241.82\,cm.
This is our largest error across the captured sequences,
showing that accurate trajectory estimation remains challenging
in this recording. Overall, the results show that EventGS-SLAM lowers
trajectory error across a range of real acquisition conditions,
with consistent gains across the meeting-room recordings and
substantial reductions in the two challenging corridor recordings.

\begin{figure*}[!t]
    \centering
    \includegraphics[
        width=\textwidth,
        height=0.85\textheight,
        keepaspectratio
    ]{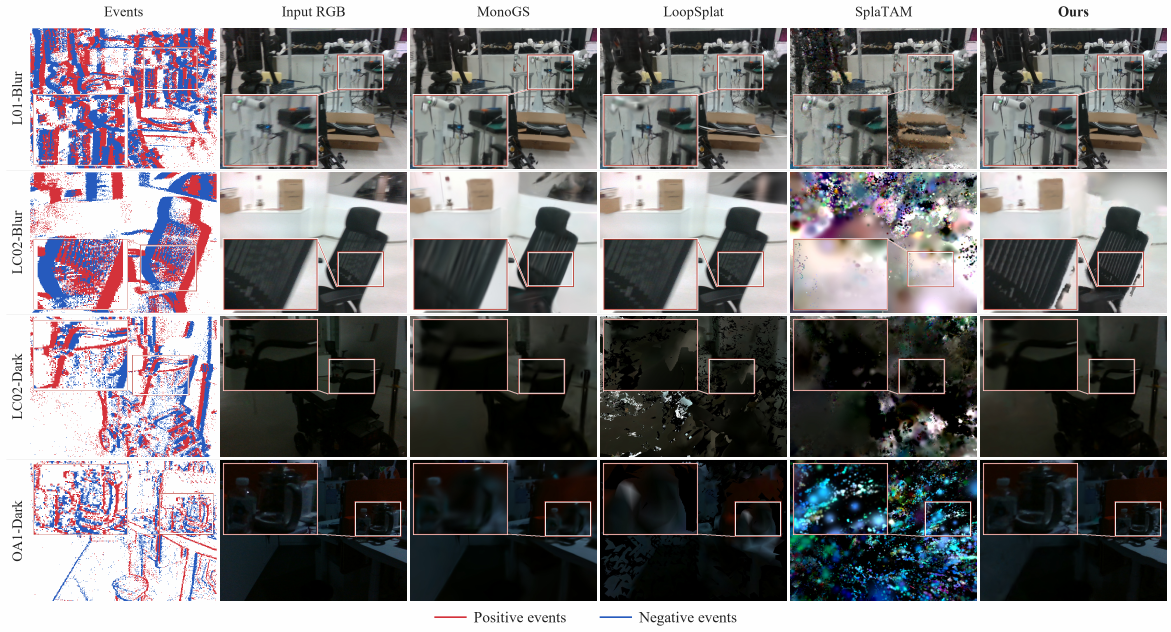}
    \caption{Qualitative comparison on \textbf{real-world sequences} under motion blur and low illumination. Red and blue indicate positive and negative events accumulated over 50\,ms windows, respectively. Enlarged insets highlight corresponding local regions across event observations, RGB images, and reconstructed views.}
    \label{fig:real_event_qualitative}
\end{figure*}

\subsubsection{Reconstruction under Real Visual Degradations}

Fig.~\ref{fig:real_event_qualitative} compares the rendered views
of EventGS-SLAM and the baselines alongside the input RGB frames
and event visualizations. The enlarged regions show how motion
blur and low illumination affect the reconstruction of local
scene details.

In the motion-blurred example from Link Corridor~02, the inset
focuses on the parallel slats of a chair back. The chair remains
recognizable in the RGB input, but several adjacent slats merge
into a blurred pattern. MonoGS recovers the overall shape of the
chair, with softer transitions between adjacent slats. LoopSplat
preserves part of the repeated pattern, although several bars
remain difficult to distinguish. The corresponding SplaTAM
region contains strong color artifacts that obscure the chair
back. In the EventGS-SLAM rendering, more of the slats remain
individually distinguishable across the inset, and the outer
edge of the chair back is more clearly separated from the bright
background. This example shows that the reconstruction preserves
both the outline of the chair and finer structure within it.

In the low-light example from Office Area~01, the inset shows
a container and a smaller bottle on a countertop. EventGS-SLAM
preserves the subdued appearance of the scene while retaining
the curved lower outline of the container and its separation
from the adjacent bottle. These boundaries are softer in the
MonoGS rendering. The LoopSplat rendering contains irregular
dark patches around the objects, and bright colored speckles
obscure much of the corresponding region in SplaTAM. Fine
surface detail remains difficult to resolve in the EventGS-SLAM
rendering, but the shapes and relative positions of the objects
are easier to interpret. Together, the two examples illustrate
different advantages of the reconstructed views: clearer
separation of repeated thin structures under motion blur and
more recognizable object boundaries under low illumination.

\subsection{Ablation Studies}
\label{sec:exp_ablation}

We evaluate the adapted foundation model-based pose prior,
decoupled mapping supervision, corrected-trajectory loop re-search,
internal Gaussian refinement, and the optional time-surface (TS)
constraint through component-level experiments. We additionally
analyze submap granularity using separate mapping-view and
held-out-view evaluations. In each controlled comparison, we vary the
component under study and hold the remaining settings fixed. For the
tracking ablations, the table captions specify the trajectory stage
and alignment used to compute ATE.

\subsubsection{Effect of the adapted foundation model-based pose prior}
The DEV-Indoors pose-prior ablation follows the same
leave-one-environment-out split as the main experiments,
as described in Sec.~IV-A1. Table~IX compares
constant-velocity initialization with two MASt3R-based
pose priors. The official
prior uses the released MASt3R weights. The adapted prior starts from the same weights and uses
the offline event-guided distillation described above. Both priors provide
initial poses to the same tracker.
Our trained prior achieves the lowest ATE on five of the six
evaluated sequences, while the pretrained prior remains
more accurate on L01.
These results support adapting the learned pose prior
to the target observations.

\begin{table}[!tbp]
  \centering
  \scriptsize
  \setlength{\tabcolsep}{2.5pt}
  \renewcommand{\arraystretch}{1.10}

    \begin{tabular*}{\columnwidth}{@{\extracolsep{\fill}}lrrrrrr@{}}
      \toprule
      Pose initializer
      & \shortstack{Room\\Blur}
      & \shortstack{Room\\Dark}
      & \shortstack{Workshop\\Blur}
      & \shortstack{Workshop\\Dark}
      & L01 & M04 \\
      \midrule
      Constant velocity
      & 3.87 & 1.23 & 3.43 & 1.27 & 12.46 & 20.85 \\
      Official MASt3R
      & 1.23 & 1.32 & 3.01 & 0.41 & \textbf{12.45} & 19.77 \\
      Adapted MASt3R
      & \textbf{1.21} & \textbf{1.19} & \textbf{2.84}
      & \textbf{0.40} & 15.59 & \textbf{18.46} \\
      \bottomrule
    \end{tabular*}

  \vspace{4pt}
  \captionsetup{
    justification=centering,
    singlelinecheck=false
  }
  \caption{Pose-initialization ablation. ATE RMSE (cm) is computed after
full-sequence $\mathrm{Sim}(3)$ alignment.}
  \label{tab:pose_prior_ablation}
\end{table}

\subsubsection{Decoupled mapping supervision}
Table~\ref{tab:mapping_supervision_ablation} evaluates
luminance, chrominance, and depth supervision with fixed
estimated poses and the same optimization budget.
Results are averaged over three paired seeds, with Mean
giving equal weight to the three conditions.
Replacing RGB-derived luminance with reconstructed luminance
improves mean held-out PSNR from 28.29 to 31.70\,dB,
while removing chrominance supervision reduces it to 31.45\,dB.
Removing depth supervision increases mean rendered-depth
MAE from 1.105 to 9.092\,cm.
These results demonstrate the complementary roles of
reconstructed luminance, RGB chrominance, and depth
in appearance fitting and geometric reconstruction.

\begin{table}[!tbp]
  \centering
  \scriptsize
  \setlength{\tabcolsep}{2.5pt}
  \renewcommand{\arraystretch}{1.10}

  \begin{tabular*}{\columnwidth}
    {@{\extracolsep{\fill}}lcccc@{}}
    \toprule
    \multicolumn{5}{c}{
      (a) Appearance supervision: PSNR (dB) $\uparrow$
    } \\
    \midrule
    Configuration & Office1 & Office3 & Room-Blur & Mean \\
    \midrule
    RGB luminance
    & 33.61 & 23.75 & 27.50 & 28.29 \\
    w/o chrominance loss
    & 36.97 & 26.93 & 30.46 & 31.45 \\
    \textbf{Full mapping model}
    & \textbf{37.56}
    & \textbf{26.98}
    & \textbf{30.55}
    & \textbf{31.70} \\
    \midrule
    \multicolumn{5}{c}{
      (b) Depth supervision: depth MAE (cm) $\downarrow$
    } \\
    \midrule
    Configuration & Office1 & Office3 & Room-Blur & Mean \\
    \midrule
    w/o depth loss
    & 10.647 & 7.707 & 8.921 & 9.092 \\
    \textbf{Full mapping model}
    & \textbf{0.266}
    & \textbf{1.036}
    & \textbf{2.012}
    & \textbf{1.105} \\
    \bottomrule
  \end{tabular*}

  \vspace{4pt}
  \captionsetup{
    justification=centering,
    singlelinecheck=false
  }
  \caption{Mapping supervision ablation.}
  \label{tab:mapping_supervision_ablation}
\end{table}

\subsubsection{Effect of the time-surface constraint}
Table~\ref{tab:ts_after_pgo} compares tracking with and
without the TS constraint under otherwise matched settings.
Enabling TS reduces ATE from 3.89 to 2.90\,cm on Room-Blur
and from 1.19 to 1.12\,cm on Room-Dark, corresponding to
reductions of 25.58\% and 6.54\%, respectively.
On the four real-world sequences, TS also lowers ATE,
with the largest reduction of 18.06\% on M01,
where ATE decreases from 17.77 to 14.56\,cm.
These results support the use of temporal event information
as a supplementary constraint for camera tracking.

\begin{table}[!tbp]
  \centering
  \scriptsize
  \setlength{\tabcolsep}{2.5pt}
  \renewcommand{\arraystretch}{1.10}

  \begin{tabular*}{\columnwidth}
    {@{\extracolsep{\fill}}lrrrrrr@{}}
    \toprule
    Configuration
    & Room-Blur & Room-Dark & L02 & LC01 & M01 & M02 \\
    \midrule
    TS off
    & 3.89 & 1.19 & 29.45 & 81.51 & 17.77 & 29.73 \\
    TS on
    & \textbf{2.90}
    & \textbf{1.12}
    & \textbf{28.87}
    & \textbf{79.31}
    & \textbf{14.56}
    & \textbf{28.97} \\
    Reduction (\%)
    & 25.58 & 6.54 & 1.97 & 2.70 & 18.06 & 2.56 \\
    \bottomrule
  \end{tabular*}

  \vspace{4pt}
  \captionsetup{
    justification=centering,
    singlelinecheck=false
  }
  \caption{Time-surface ablation (ATE RMSE in cm). For DEV-Indoors,
the pose-graph-optimized trajectories are evaluated after
full-sequence $\mathrm{SE}(3)$ alignment.}
  \label{tab:ts_after_pgo}
\end{table}

\subsubsection{Effect of corrected-trajectory loop re-search}

We evaluate corrected-trajectory loop re-search using full-sequence
backend controls with matched frontend settings and pose-graph
solve schedules. Both variants retain ordinary online loop closure;
only the additional re-search stage is disabled in the control.
On Room-Blur, re-search adds 177 constraints and reduces
full-sequence ATE from 5.600 to 3.867\,cm, an improvement of
30.93\%.

As shown in Table~\ref{tab:research_selected_sequences},
re-search also reduces ATE by 10.86\% on Office4, 4.89\% on
Office3, and 3.30\% on Apartment-Dark. These comparisons show
that corrected-trajectory re-search can further reduce trajectory
error beyond ordinary online loop closure and pose-graph
optimization.

\begin{table}[t]
\centering
\scriptsize
\setlength{\tabcolsep}{2pt}
\renewcommand{\arraystretch}{1.10}

\begin{tabular*}{\columnwidth}
{@{\extracolsep{\fill}}l*{6}{c}@{}}
\toprule
& \multicolumn{6}{c}{Replica} \\
\cmidrule(lr){2-7}
Configuration
& Office1 & Office2 & Office3 & Office4 & Room0 & Room2 \\
\midrule
Without re-search
& 1.75 & 3.57 & 2.29 & 3.24 & 1.23 & 2.70 \\
With re-search
& \textbf{1.72} & \textbf{3.55} & \textbf{2.18}
& \textbf{2.89} & \textbf{1.21} & \textbf{2.66} \\
Reduction (\%)
& 1.59 & 0.57 & 4.89 & 10.86 & 1.49 & 1.53 \\
\bottomrule
\end{tabular*}

\vspace{5pt}

\begin{tabular*}{\columnwidth}
{@{\extracolsep{\fill}}l*{5}{c}@{}}
\toprule
& \multicolumn{5}{c}{DEV-Indoors} \\
\cmidrule(lr){2-6}
Configuration
& Rm blur & Rm dark & Apt dark & Wkp blur & Wkp dark \\
\midrule
Without re-search
& 5.60 & 0.88 & 2.05 & 2.29 & 1.28 \\
With re-search
& \textbf{3.87} & \textbf{0.87} & \textbf{1.98}
& \textbf{2.26} & \textbf{1.28} \\
Reduction (\%)
& 30.93 & 0.97 & 3.30 & 1.46 & 0.26 \\
\bottomrule
\end{tabular*}

\caption{Corrected-trajectory re-search ablation on selected
Replica and DEV-Indoors sequences.
Values are SE(3)-aligned ATE RMSE in cm.}
\label{tab:research_selected_sequences}
\end{table}

\subsubsection{Effect of internal Gaussian refinement}

We evaluate internal Gaussian refinement through a local replay
on all eight Replica scenes. Maps are initialized from raw
estimated odometry and then receive graph-based pose correction.
The two fitting variants use the same additional optimization
budget, and all variants are evaluated using identical final
estimated camera poses.

As shown in Table~\ref{tab:internal_gaussian_refinement},
corrected-pose refinement improves mean held-out PSNR by
1.48\,dB over equal-budget fitting with old relative poses,
while reducing depth MAE from 1.260 to 0.969\,cm.
Mean held-out PSNR improves across all eight scenes.
These results support propagating trajectory correction into
internal Gaussian parameters to improve reconstruction quality.

\begin{table}[t]
\centering
\scriptsize
\setlength{\tabcolsep}{3pt}

\resizebox{\columnwidth}{!}{%
\begin{tabular}{@{}lrrrr@{}}
\toprule
& Mapping & \multicolumn{3}{c}{Held-out views} \\
\cmidrule(lr){2-2}
\cmidrule(l){3-5}
Variant & PSNR & PSNR & SSIM & MAE \\
\midrule
Rigid placement
& 30.26 & 29.57 & 0.893 & 1.241 \\
Equal-budget fit, old poses
& 30.31 & 29.61 & 0.893 & 1.260 \\
Refinement, corrected poses
& \textbf{31.90}
& \textbf{31.09}
& \textbf{0.913}
& \textbf{0.969} \\
\bottomrule
\end{tabular}%
}

\caption{Internal Gaussian refinement on Replica in a local
estimated-pose replay. Entries are averaged over all eight scenes,
two windows per scene, and three seeds. PSNR is in dB and
held-out depth MAE is in cm. Held-out views are excluded
from fitting.}
\label{tab:internal_gaussian_refinement}
\end{table}

\subsubsection{Submap Granularity}

We evaluate submap spans of 30, 60, and 120 frames on all eight
Replica scenes, using two fixed 120-frame windows per scene and
three random seeds. Each window contains 20 mapping views and
20 interleaved held-out views excluded from Gaussian fitting.
Estimated camera poses and the optimization budget of 250 steps
per mapping view are fixed across variants.

As shown in Table~\ref{tab:submap_granularity}, increasing the span
from 30 to 120 frames improves held-out PSNR by 0.450\,dB and
reduces held-out depth MAE from 1.679 to 0.965\,cm, despite a
decrease in mapping-view PSNR. The mapping-to-held-out PSNR gap
narrows from 1.729 to 0.455\,dB. Meanwhile, the largest individual
submap increases from approximately 273k to 601k Gaussians.
These results indicate a trade-off between held-out reconstruction
quality and individual submap size within this local fixed-pose
evaluation.

\begin{table}[t]
\centering
\small
\setlength{\tabcolsep}{4pt}
\begin{tabular}{cccc}
\toprule
Span & Mapping PSNR & Held-out PSNR & Depth MAE \\
(frames) & (dB)$\uparrow$ & (dB)$\uparrow$ & (cm)$\downarrow$ \\
\midrule
30  & 30.980 & 29.251 & 1.679 \\
60  & 30.400 & 29.530 & 1.220 \\
120 & 30.156 & 29.701 & 0.965 \\
\bottomrule
\end{tabular}
\caption{Submap granularity analysis on Replica.
Results are averaged over all eight scenes, both windows,
and three random seeds.
Depth MAE is evaluated on held-out views.}
\label{tab:submap_granularity}
\end{table}

\section{Conclusion}
\label{sec:conclusion}

We presented EventGS-SLAM, an event-guided RGB-D Gaussian SLAM system for motion-blurred and low-illumination observations.
The system couples latent luminance reconstruction and luminance--chrominance-decoupled mapping with an event-trained geometric tracking frontend and Gaussian pixel-level pose refinement.
Its multi-submap backend combines trajectory optimization, corrected-trajectory loop re-search, and pose-guided internal Gaussian refinement to propagate global corrections into the map.
Experiments on Blur Replica and DEV-Indoors demonstrate improved tracking and reconstruction under visual degradation, while the 11 real-world sequences show improved trajectory agreement with a LiDAR--inertial reference under similarity alignment.
The separate tracking, appearance, and geometry evaluations emphasize that reliable pose estimation and high-quality Gaussian reconstruction are complementary objectives.

\balance
\bibliographystyle{IEEEtran}
\bibliography{egbib}

\end{document}

%% file: tex/00_blur_replica_ate.tex
\begin{table}[tbp]
  \centering
  \setlength{\tabcolsep}{1.1pt}
  \renewcommand{\arraystretch}{1.08}
  \resizebox{\columnwidth}{!}{%
    \begin{tabular}{lccccccccc}
    \toprule
    \multicolumn{1}{c}{Method} & \multicolumn{1}{c}{Office0} & \multicolumn{1}{c}{Office1} & \multicolumn{1}{c}{Office2} & \multicolumn{1}{c}{Office3} & \multicolumn{1}{c}{Office4} & \multicolumn{1}{c}{Room0} & \multicolumn{1}{c}{Room1} & \multicolumn{1}{c}{Room2} & \multicolumn{1}{c}{Avg.} \\
    \midrule
    NICE-SLAM ~\cite{niceslam}& 4.74 & 8.07 & 7.40 & 10.04 & 48.77 & 14.74 & 12.48 & 69.15 & 21.92 \\
    \midrule
    Co-SLAM ~\cite{coslam}& 3.65 & 3.26 & \second{4.49} & 7.45 & 4.61 & 4.31 & 3.83 & 4.18 & \second{4.47} \\
    \midrule
    ESLAM ~\cite{eslam}& 4.30 & 4.53 & 5.56 & 7.60 & 8.99 & 7.53 & 5.05 & 10.62 & 6.77 \\
    \midrule
    MonoGS ~\cite{monogs}& 5.50 & \second{2.37} & 5.45 & \second{3.03} & 5.12 & 2.29 & 5.46 & 7.13 & 4.54 \\
    \midrule
    SplaTAM ~\cite{splatam}& 4.13 & 3.82 & 55.64 & 6.23 & 3.91 & 3.36 & 3.92 & 2.72 & 10.47 \\
    \midrule
    MASt3R-SLAM ~\cite{mast3rslam}& 7.30 & 11.01 & 9.92 & 16.03 & 13.32 & 16.27 & 18.45 & 11.71 & 13.00 \\
    \midrule
    LoopSplat ~\cite{loopsplat}& \second{2.98} & 2.97 & 33.64 & 43.56 & \second{3.57} & \second{2.04} & \second{2.88} & \second{2.52} & 11.77 \\
    \midrule
    Ours & \best{1.01} & \best{1.70} & \best{3.57} & \best{2.03} & \best{2.81} & \best{1.14} & \best{2.01} & \best{2.26} & \best{2.07} \\
    \bottomrule
    \end{tabular}
  }
  \vspace{4pt}
  \captionsetup{justification=centering,singlelinecheck=false}
  \caption{Tracking on Blur Replica (ATE RMSE in cm). Averages cover all eight scenes. Dark and light green indicate the best and second-best values, respectively.}
  \label{tab:blur_replica_ate}
\end{table}

%% file: tex/01_dev_indoors_ate.tex
\begin{table}[!tbp]
  \centering
  \setlength{\tabcolsep}{1.1pt}
  \renewcommand{\arraystretch}{1.08}
  \resizebox{\columnwidth}{!}{%
    \begin{tabular}{lccccccccc}
    \toprule
    Method & Rm norm & Rm blur & Rm dark
    & Apt norm & Apt blur & Apt dark
    & Wkp norm & Wkp blur & Wkp dark \\
    \midrule
    iMAP~\cite{imap}
    & 41.08 & 50.58 & 70.77
    & 25.75 & 14.41 & $1.06\times10^{5}$
    & 276.91 & 891.86 & 345.21 \\
    NICE-SLAM~\cite{niceslam}
    & 17.06 & 29.54 & 30.53
    & 25.17 & 44.22 & 48.28
    & 258.42 & 274.97 & 265.48 \\
    Co-SLAM~\cite{coslam}
    & 10.71 & 10.88 & 26.64
    & 10.02 & 13.03 & 30.75
    & 7.96 & 14.37 & 17.88 \\
    ESLAM~\cite{eslam}
    & 10.72 & 15.55 & 40.42
    & 9.99 & 12.79 & 12.39
    & 7.01 & 15.07 & 7.97 \\
    EN-SLAM~\cite{enslam}
    & 9.62 & 9.72 & 9.94
    & \second{8.62} & \second{8.77} & \second{9.21}
    & \second{6.74} & \second{7.51} & \second{6.94} \\
    MonoGS~\cite{monogs}
    & 79.99 & 149.87 & 24.67
    & 174.84 & 180.03 & 135.54
    & 75.22 & 14.20 & 262.21 \\
    SplaTAM~\cite{splatam}
    & 10.56 & 11.42 & 13.01
    & 279.20 & 341.88 & 356.30
    & 10.28 & 10.12 & 10.66 \\
    MASt3R-SLAM~\cite{mast3rslam}
    & 19.18 & 26.66 & 24.54
    & 344.49 & 446.45 & 408.28
    & 147.71 & 253.15 & 348.63 \\
    LoopSplat~\cite{loopsplat}
    & \second{4.34} & \second{4.68} & \second{7.59}
    & 227.11 & 9576.89 & 451.13
    & 16.50 & 13.09 & 19.74 \\
    Ours
    & \best{2.02} & \best{3.59} & \best{1.19}
    & \best{2.14} & \best{5.59} & \best{3.00}
    & \best{1.16} & \best{2.64} & \best{1.16} \\
    \bottomrule
    \end{tabular}%
  }
  \vspace{4pt}
  \captionsetup{justification=centering,singlelinecheck=false}
  \caption{Tracking on DEV-Indoors (ATE RMSE in cm).
  Lower values indicate better tracking accuracy.}
  \label{tab:dev_ate}
\end{table}

%% file: tex/02_blur_replica_mapping.tex
\begin{table}[!tbp]
  \centering
  \footnotesize
  \setlength{\tabcolsep}{1.1pt}
  \renewcommand{\arraystretch}{0.96}
  \setlength{\aboverulesep}{0.30ex}
  \setlength{\belowrulesep}{0.40ex}
\resizebox{\columnwidth}{!}{%
    \begin{tabular}{llccccccccc}
      \toprule
      Method & Metric & Office0 & Office1 & Office2 & Office3 & Office4
      & Room0 & Room1 & Room2 & Avg. \\
      \midrule

      \multirow{3}{*}{NICE-SLAM~\cite{niceslam}}
      & PSNR (dB) $\uparrow$
      & 25.68 & 27.74 & 20.33 & 19.65 & 17.87
      & 20.33 & 21.61 & 20.03 & 21.66 \\
      & SSIM $\uparrow$
      & 0.8432 & 0.8609 & 0.7943 & 0.7611 & 0.7918
      & 0.6604 & 0.7691 & 0.7792 & 0.7825 \\
      & LPIPS $\downarrow$
      & 0.4787 & 0.3391 & 0.3865 & 0.3870 & 0.4620
      & 0.5256 & 0.4530 & 0.4792 & 0.4389 \\
      \midrule

      \multirow{3}{*}{Co-SLAM~\cite{coslam}}
      & PSNR (dB) $\uparrow$
      & 28.40 & 30.57 & 22.79 & 22.30 & 26.13
      & 22.61 & 25.18 & 25.16 & 25.39 \\
      & SSIM $\uparrow$
      & 0.8632 & 0.8855 & 0.8124 & 0.7825 & 0.8603
      & 0.6845 & 0.7784 & 0.8133 & 0.8100 \\
      & LPIPS $\downarrow$
      & 0.4630 & 0.3337 & 0.3836 & 0.3713 & 0.3599
      & 0.5137 & 0.4375 & 0.4054 & 0.4085 \\
      \midrule

      \multirow{3}{*}{ESLAM~\cite{eslam}}
      & PSNR (dB) $\uparrow$
      & 27.71 & 29.70 & 21.97 & 21.77 & 23.47
      & 22.11 & 24.45 & 24.20 & 24.42 \\
      & SSIM $\uparrow$
      & 0.8611 & 0.8800 & 0.8065 & 0.7801 & 0.8441
      & 0.6840 & 0.7750 & 0.8013 & 0.8040 \\
      & LPIPS $\downarrow$
      & 0.4390 & \second{0.3213} & \second{0.3713}
      & \second{0.3572} & 0.3588 & \second{0.5030}
      & \second{0.4195} & \second{0.3980} & \second{0.3960} \\
      \midrule

      \multirow{3}{*}{MonoGS~\cite{monogs}}
      & PSNR (dB) $\uparrow$
      & \second{30.88} & 31.92 & \second{24.86} & \second{24.46}
      & 28.16 & 24.02 & 26.30 & 26.62 & \second{27.15} \\
      & SSIM $\uparrow$
      & \second{0.8900} & \second{0.9055} & \second{0.8433}
      & \second{0.8258} & \second{0.8851} & \second{0.7176}
      & \second{0.7941} & \second{0.8349} & \second{0.8370} \\
      & LPIPS $\downarrow$
      & 0.4234 & 0.3261 & 0.4060 & 0.4052 & 0.3697
      & 0.5504 & 0.4299 & 0.4374 & 0.4185 \\
      \midrule

      \multirow{3}{*}{SplaTAM~\cite{splatam}}
      & PSNR (dB) $\uparrow$
      & 28.99 & 31.09 & 19.41 & 22.80 & 26.42
      & 23.63 & 25.42 & 26.32 & 25.51 \\
      & SSIM $\uparrow$
      & 0.8715 & 0.8871 & 0.7592 & 0.7902 & 0.8531
      & 0.7062 & 0.7744 & 0.8251 & 0.8084 \\
      & LPIPS $\downarrow$
      & \second{0.4079} & 0.3249 & 0.4734 & 0.3998 & 0.3740
      & 0.5163 & 0.4231 & 0.4083 & 0.4160 \\
      \midrule

      \multirow{3}{*}{LoopSplat~\cite{loopsplat}}
      & PSNR (dB) $\uparrow$
      & 30.44 & \second{32.03} & 23.67 & 22.26 & \second{28.37}
      & \second{24.15} & \second{26.51} & \second{26.96} & 26.80 \\
      & SSIM $\uparrow$
      & 0.8843 & 0.9039 & 0.8208 & 0.7808 & 0.8821
      & 0.7121 & 0.7897 & 0.8327 & 0.8258 \\
      & LPIPS $\downarrow$
      & 0.4175 & 0.3291 & 0.4100 & 0.4286 & \second{0.3534}
      & 0.5214 & 0.4275 & 0.4139 & 0.4127 \\
      \midrule

      \multirow{3}{*}{Ours}
      & PSNR (dB) $\uparrow$
      & \best{34.45} & \best{36.42} & \best{29.41} & \best{27.46}
      & \best{29.67} & \best{26.80} & \best{30.28} & \best{31.81} & \best{30.79} \\
      & SSIM $\uparrow$
      & \best{0.9402} & \best{0.9426} & \best{0.9251} & \best{0.8928}
      & \best{0.8950} & \best{0.8894} & \best{0.9281} & \best{0.9185} & \best{0.9165} \\
      & LPIPS $\downarrow$
      & \best{0.2120} & \best{0.2696} & \best{0.2533} & \best{0.1786}
      & \best{0.2340} & \best{0.2557} & \best{0.3108} & \best{0.2779} & \best{0.2490} \\
      \bottomrule
    \end{tabular}%
  }
  \vspace{4pt}
  \captionsetup{justification=centering,singlelinecheck=false}
  \caption{Appearance reconstruction on Blur Replica.
  PSNR is reported in dB. Higher PSNR and SSIM and lower LPIPS
  indicate better reconstruction quality. Averages cover all eight
  scenes.}
  \label{tab:blur_replica_render}
\end{table}

%% file: tex/03_dev_indoors_mapping.tex
\begin{table}[!tbp]
  \centering
  \setlength{\tabcolsep}{1.1pt}
  \renewcommand{\arraystretch}{1.08}
  \resizebox{\columnwidth}{!}{%
    \begin{tabular}{llccccccccc}
      \toprule
      Method & Metric
      & Rm norm & Rm blur & Rm dark
      & Apt norm & Apt blur & Apt dark
      & Wkp norm & Wkp blur & Wkp dark \\
      \midrule

      \multirow{3}{*}{NICE-SLAM~\cite{niceslam}}
      & PSNR $\uparrow$
      & 13.65 & 18.24 & 28.09
      & 14.23 & 17.50 & 28.37
      & 10.69 & 13.07 & 5.67 \\
      & SSIM $\uparrow$
      & 0.457 & 0.623 & 0.828
      & 0.445 & 0.573 & 0.853
      & 0.549 & 0.635 & 0.071 \\
      & LPIPS $\downarrow$
      & 0.646 & 0.485 & 0.349
      & 0.673 & 0.552 & 0.325
      & 0.806 & 0.765 & 0.983 \\
      \midrule

      \multirow{3}{*}{Co-SLAM~\cite{coslam}}
      & PSNR $\uparrow$
      & 23.16 & 24.86 & 31.22
      & 22.79 & 23.85 & 32.45
      & 24.12 & \second{25.11} & 39.13 \\
      & SSIM $\uparrow$
      & 0.785 & 0.830 & 0.883
      & 0.768 & 0.799 & 0.925
      & 0.821 & \second{0.846} & 0.962 \\
      & LPIPS $\downarrow$
      & 0.487 & 0.428 & 0.392
      & 0.515 & 0.523 & 0.289
      & 0.462 & 0.451 & 0.183 \\
      \midrule

      \multirow{3}{*}{ESLAM~\cite{eslam}}
      & PSNR $\uparrow$
      & 19.52 & 20.70 & 28.48
      & 18.68 & 15.11 & 31.15
      & 16.38 & 18.35 & 31.08 \\
      & SSIM $\uparrow$
      & 0.670 & 0.715 & 0.841
      & 0.614 & 0.518 & 0.895
      & 0.519 & 0.603 & 0.905 \\
      & LPIPS $\downarrow$
      & 0.522 & 0.487 & 0.414
      & 0.606 & 0.836 & 0.285
      & 0.688 & 0.664 & 0.255 \\
      \midrule

      \multirow{3}{*}{EN-SLAM~\cite{enslam}}
      & PSNR $\uparrow$
      & 23.72 & \second{25.11} & 32.64
      & 23.08 & \second{24.53} & 31.26
      & 23.83 & \second{25.11} & 39.38 \\
      & SSIM $\uparrow$
      & 0.808 & \second{0.840} & 0.911
      & 0.777 & \second{0.821} & 0.909
      & 0.810 & \best{0.848} & 0.963 \\
      & LPIPS $\downarrow$
      & 0.468 & 0.423 & 0.349
      & 0.510 & 0.493 & 0.358
      & 0.481 & 0.448 & 0.182 \\
      \midrule

      \multirow{3}{*}{MonoGS~\cite{monogs}}
      & PSNR $\uparrow$
      & 18.79 & 18.44 & 5.50
      & 20.14 & 19.88 & 6.91
      & 18.90 & 21.87 & 5.77 \\
      & SSIM $\uparrow$
      & 0.697 & 0.669 & 0.171
      & 0.743 & 0.732 & 0.171
      & 0.668 & 0.721 & 0.076 \\
      & LPIPS $\downarrow$
      & 0.568 & 0.622 & 0.839
      & 0.579 & 0.621 & 0.857
      & 0.556 & 0.515 & 0.927 \\
      \midrule

      \multirow{3}{*}{SplaTAM~\cite{splatam}}
      & PSNR $\uparrow$
      & 22.77 & 21.25 & 5.55
      & 15.50 & 13.53 & 6.47
      & 20.94 & 20.52 & 5.90 \\
      & SSIM $\uparrow$
      & 0.747 & 0.722 & 0.168
      & 0.596 & 0.510 & 0.124
      & 0.669 & 0.668 & 0.072 \\
      & LPIPS $\downarrow$
      & 0.399 & 0.482 & 0.808
      & 0.730 & 0.769 & 0.902
      & 0.468 & 0.522 & 0.904 \\
      \midrule

      \multirow{3}{*}{LoopSplat~\cite{loopsplat}}
      & PSNR $\uparrow$
      & \second{32.67} & 23.56 & \second{42.28}
      & \second{31.10} & 23.91 & \second{38.02}
      & \second{34.86} & 24.06 & \best{46.49} \\
      & SSIM $\uparrow$
      & \second{0.933} & 0.770 & \second{0.970}
      & \second{0.898} & 0.774 & \second{0.943}
      & \second{0.926} & 0.755 & \best{0.984} \\
      & LPIPS $\downarrow$
      & \second{0.094} & \second{0.341} & \best{0.048}
      & \second{0.136} & \second{0.352} & \best{0.076}
      & \second{0.094} & \second{0.369} & \best{0.028} \\
      \midrule

      \multirow{3}{*}{Ours}
      & PSNR $\uparrow$
      & \best{35.13} & \best{27.95} & \best{43.34}
      & \best{31.79} & \best{29.51} & \best{38.07}
      & \best{35.27} & \best{27.05} & \second{42.31} \\
      & SSIM $\uparrow$
      & \best{0.949} & \best{0.858} & \best{0.978}
      & \best{0.915} & \best{0.869} & \best{0.948}
      & \best{0.933} & 0.821 & \second{0.964} \\
      & LPIPS $\downarrow$
      & \best{0.078} & \best{0.244} & \second{0.051}
      & \best{0.135} & \best{0.224} & \second{0.096}
      & \best{0.072} & \best{0.321} & \second{0.063} \\
      \bottomrule
    \end{tabular}%
  }
  \vspace{4pt}
  \captionsetup{justification=centering,singlelinecheck=false}
  \caption{Quantitative appearance reconstruction on DEV-Indoors.
  PSNR is reported in dB.
  Higher PSNR and SSIM and lower LPIPS indicate better
  reconstruction quality.
}
  \label{tab:dev_appearance}
\end{table}

%% file: tex/04_geo_replica.tex
\begin{table}[!tbp]
  \centering
  \setlength{\tabcolsep}{1.1pt}
  \renewcommand{\arraystretch}{1.08}
  \resizebox{\columnwidth}{!}{%
    \begin{tabular}{llccccccccc}
      \toprule
      \multicolumn{1}{c}{Method} & \multicolumn{1}{c}{Metric}
      & Office0 & Office1 & Office2 & Office3 & Office4
      & Room0 & Room1 & Room2 & Avg. \\
      \midrule

      \multirow{4}{*}{NICE-SLAM~\cite{niceslam}}
      & Acc. (cm) $\downarrow$ & 4.67 & 7.20 & 6.68 & 8.42 & 20.86 & 6.23 & 8.23 & 37.78 & 12.51 \\
      & Comp. (cm) $\downarrow$ & 4.26 & 5.06 & 2.31 & 4.47 & 18.60 & 3.64 & 5.32 & 30.65 & 9.29 \\
      & Comp.Ratio (\%) $\uparrow$ & 71.91 & 57.10 & 94.45 & 66.87 & 27.27 & 78.06 & 64.11 & 11.58 & 58.92 \\
      & Depth L1 (cm) $\downarrow$ & 5.79 & 7.12 & 4.17 & 12.25 & 64.35 & 7.46 & 7.41 & 90.66 & 24.90 \\
      \midrule

      \multirow{4}{*}{Co-SLAM~\cite{coslam}}
      & Acc. (cm) $\downarrow$ & 14.15 & 17.82 & 40.10 & 31.52 & 12.33 & 9.42 & 48.24 & 24.65 & 24.78 \\
      & Comp. (cm) $\downarrow$ & 3.70 & \second{1.99} & 2.30 & \second{2.27} & 2.03 & \best{1.74} & \second{1.86} & \second{1.80} & \second{2.21} \\
      & Comp.Ratio (\%) $\uparrow$ & 79.39 & \best{98.41} & 96.19 & 96.33 & 98.30 & \best{97.61} & 98.62 & \second{98.09} & \second{95.37} \\
      & Depth L1 (cm) $\downarrow$ & \second{5.41} & \second{2.24} & \second{3.27} & \second{3.64} & \second{3.02} & \best{2.86} & 2.44 & \second{3.22} & \second{3.26} \\
      \midrule

      \multirow{4}{*}{ESLAM~\cite{eslam}}
      & Acc. (cm) $\downarrow$ & \second{3.90} & 9.67 & 9.80 & 13.10 & 6.97 & 13.39 & 10.66 & 9.69 & 9.65 \\
      & Comp. (cm) $\downarrow$ & 3.46 & 2.57 & \second{1.85} & 2.46 & 2.49 & 2.43 & \best{1.67} & 2.26 & 2.40 \\
      & Comp.Ratio (\%) $\uparrow$ & 80.11 & 94.28 & \second{98.18} & \second{96.41} & 94.47 & 96.78 & \second{99.17} & 94.34 & 94.22 \\
      & Depth L1 (cm) $\downarrow$ & 5.49 & 3.08 & 3.64 & 5.32 & 4.91 & 4.61 & \second{2.17} & 5.30 & 4.31 \\
      \midrule

      \multirow{4}{*}{MonoGS~\cite{monogs}}
      & Acc. (cm) $\downarrow$ & 8.16 & 5.65 & \second{5.89} & 9.90 & 6.68 & 4.84 & 6.39 & 8.98 & \second{7.06} \\
      & Comp. (cm) $\downarrow$ & 5.45 & 3.54 & 4.98 & 6.71 & 5.94 & 4.77 & 4.61 & 7.10 & 5.39 \\
      & Comp.Ratio (\%) $\uparrow$ & 55.60 & 78.17 & 59.89 & 57.70 & 55.20 & 68.15 & 69.71 & 46.64 & 61.38 \\
      & Depth L1 (cm) $\downarrow$ & 10.61 & 6.13 & 9.23 & 15.22 & 15.37 & 8.53 & 7.96 & 19.95 & 11.62 \\
      \midrule

      \multirow{4}{*}{SplaTAM~\cite{splatam}}
      & Acc. (cm) $\downarrow$ & 9.00 & 3.47 & 27.69 & \second{7.22} & 6.73 & 5.41 & 4.47 & 6.50 & 8.81 \\
      & Comp. (cm) $\downarrow$ & 5.79 & 2.06 & 17.04 & 4.32 & 3.74 & 3.28 & 2.74 & 3.25 & 5.28 \\
      & Comp.Ratio (\%) $\uparrow$ & 44.76 & \second{94.74} & 23.91 & 70.82 & 79.48 & 86.84 & 87.24 & 88.29 & 72.01 \\
      & Depth L1 (cm) $\downarrow$ & 9.74 & 3.33 & 51.68 & 10.08 & 7.77 & 6.59 & 4.14 & 6.93 & 12.53 \\
      \midrule

      \multirow{4}{*}{LoopSplat~\cite{loopsplat}}
      & Acc. (cm) $\downarrow$ & 4.11 & \second{2.74} & 22.88 & 27.81 & \second{2.81} & \second{3.38} & \second{2.45} & \second{2.69} & 8.61 \\
      & Comp. (cm) $\downarrow$ & \second{3.36} & 2.55 & 18.12 & 22.08 & \second{1.70} & \second{1.98} & 1.99 & 1.95 & 6.71 \\
      & Comp.Ratio (\%) $\uparrow$ & \second{83.31} & 91.80 & 21.29 & 16.37 & \second{98.50} & 97.57 & 97.42 & 96.89 & 75.39 \\
      & Depth L1 (cm) $\downarrow$ & 5.71 & 3.00 & 40.50 & 54.14 & 4.27 & 4.01 & 3.27 & 5.92 & 15.10 \\
      \midrule

      \multirow{4}{*}{Ours}
      & Acc. (cm) $\downarrow$ & \best{3.79} & \best{2.21} & \best{5.78} & \best{5.27} & \best{2.54} & \best{2.18} & \best{1.79} & \best{2.13} & \best{3.21} \\
      & Comp. (cm) $\downarrow$ & \best{3.09} & \best{1.28} & \best{1.41} & \best{1.56} & \best{1.55} & 2.02 & \best{1.67} & \best{1.53} & \best{1.76} \\
      & Comp.Ratio (\%) $\uparrow$ & \best{84.12} & 93.82 & \best{98.35} & \best{97.17} & \best{98.82} & \second{97.59} & \best{99.82} & \best{99.36} & \best{96.13} \\
      & Depth L1 (cm) $\downarrow$ & \best{5.34} & \best{1.44} & \best{2.65} & \best{2.41} & \best{2.66} & \second{3.51} & \best{1.95} & \best{2.81} & \best{2.85} \\
      \bottomrule
    \end{tabular}%
  }
  \vspace{4pt}
  \captionsetup{justification=centering,singlelinecheck=false}
  \caption{Geometric reconstruction on Blur Replica. Accuracy,
  completion, and depth L1 are reported in cm. Completion ratio is
  reported as a percentage. Averages cover all eight scenes.}
  \label{tab:blur_replica_geometry}
\end{table}

%% file: tex/05_geo_dev.tex
\begin{table}[!tbp]
  \centering
  \setlength{\tabcolsep}{1.1pt}
  \renewcommand{\arraystretch}{1.08}
  \resizebox{\columnwidth}{!}{%
    \begin{tabular}{llccccccccc}
      \toprule
      Method & Metric & Rm norm & Rm blur & Rm dark
      & Apt norm & Apt blur & Apt dark
      & Wkp norm & Wkp blur & Wkp dark \\
      \midrule

      \multirow{4}{*}{iMAP~\cite{imap}}
      & Acc. $\downarrow$ & 37.16 & 37.60 & 34.30 & 25.55 & 44.29 & 54.47 & 56.40 & 51.74 & 38.12 \\
      & Comp. $\downarrow$ & 48.69 & 55.97 & 33.76 & 19.28 & 23.94 & 49.61 & 65.40 & 27.18 & 47.11 \\
      & Comp.Ratio $\uparrow$ & 37.56 & 37.76 & 39.11 & 60.03 & 46.27 & 42.56 & 12.14 & 48.44 & 40.41 \\
      & Depth L1 $\downarrow$ & 79.93 & 97.98 & 64.96 & 40.36 & 128.45 & 140.00 & 131.79 & 115.07 & 124.69 \\
      \midrule

      \multirow{4}{*}{NICE-SLAM~\cite{niceslam}}
      & Acc. $\downarrow$ & 18.49 & 18.86 & 16.69 & 21.27 & 16.51 & 19.17 & 26.35 & 22.09 & 28.40 \\
      & Comp. $\downarrow$ & 20.26 & 21.93 & 21.43 & 20.67 & 18.70 & 21.29 & 28.04 & 49.82 & 77.19 \\
      & Comp.Ratio $\uparrow$ & 60.40 & 59.03 & 58.14 & 59.60 & 63.49 & 56.55 & 50.91 & 46.00 & 35.58 \\
      & Depth L1 $\downarrow$ & 40.59 & 42.09 & 40.26 & 41.54 & 24.00 & 34.89 & 62.48 & 104.20 & 106.09 \\
      \midrule

      \multirow{4}{*}{Co-SLAM~\cite{coslam}}
      & Acc. $\downarrow$ & 10.66 & 11.36 & 12.77 & 15.47 & 16.42 & 30.71 & 13.02 & 17.59 & 19.85 \\
      & Comp. $\downarrow$ & 13.24 & 12.44 & 12.23 & 14.09 & 15.36 & 21.67 & 13.92 & 18.26 & 19.46 \\
      & Comp.Ratio $\uparrow$ & 69.22 & 76.87 & 77.26 & 70.61 & 66.75 & 55.26 & 67.92 & 61.26 & 60.70 \\
      & Depth L1 $\downarrow$ & 24.78 & 20.91 & 20.65 & 32.29 & 35.90 & 64.14 & 28.69 & 39.17 & 42.85 \\
      \midrule

      \multirow{4}{*}{ESLAM~\cite{eslam}}
      & Acc. $\downarrow$ & 9.48 & 8.58 & 11.81 & 12.86 & 16.25 & 14.85 & 9.01 & 10.01 & 10.02 \\
      & Comp. $\downarrow$ & 7.94 & 7.54 & 7.08 & \second{8.51} & 12.37 & 10.40 & 8.89 & 10.95 & 10.44 \\
      & Comp.Ratio $\uparrow$ & 84.60 & 85.69 & \second{86.70} & 82.93 & 71.53 & 80.90 & \second{83.17} & 80.02 & 81.64 \\
      & Depth L1 $\downarrow$ & 15.34 & \second{12.27} & 19.08 & 11.07 & 27.80 & 15.50 & 30.03 & 29.06 & 28.02 \\
      \midrule

      \multirow{4}{*}{EN-SLAM~\cite{enslam}}
      & Acc. $\downarrow$ & 7.48 & 10.53 & 7.07 & \second{9.46} & \second{9.91} & \second{9.34} & 9.23 & 9.28 & 9.25 \\
      & Comp. $\downarrow$ & 7.70 & 12.51 & 7.70 & 9.87 & \second{9.28} & \second{9.61} & 9.95 & 9.92 & 9.92 \\
      & Comp.Ratio $\uparrow$ & 83.00 & 74.48 & 84.26 & \second{85.36} & \second{83.40} & \second{84.01} & 82.27 & \second{82.38} & \second{82.35} \\
      & Depth L1 $\downarrow$ & 15.10 & 23.36 & 11.92 & 19.86 & 11.94 & 19.21 & 23.16 & 23.14 & 23.39 \\
      \midrule

      \multirow{4}{*}{MonoGS~\cite{monogs} }
      & Acc. $\downarrow$ & 64.20 & 48.29 & 14.24 & 45.79 & 44.49 & 54.19 & 19.13 & 18.56 & 31.48 \\
      & Comp. $\downarrow$ & 48.90 & 98.02 & 61.04 & 50.64 & 65.35 & 53.34 & 64.21 & 73.35 & 58.19 \\
      & Comp.Ratio $\uparrow$ & 15.24 & 9.68 & 11.75 & 9.81 & 8.24 & 7.11 & 9.55 & 10.21 & 7.41 \\
      & Depth L1 $\downarrow$ & 119.74 & 137.67 & 98.78 & 135.44 & 142.99 & 142.70 & 140.05 & 148.56 & 143.09 \\
      \midrule

      \multirow{4}{*}{SplaTAM~\cite{splatam} }
      & Acc. $\downarrow$ & \second{4.54} & 6.00 & \second{5.51} & 46.23 & 59.11 & 61.51 & \second{4.02} & \second{4.28} & \second{4.13} \\
      & Comp. $\downarrow$ & \second{5.05} & \second{6.41} & \second{5.83} & 57.77 & 75.02 & 61.14 & \second{5.09} & 5.56 & \second{4.76} \\
      & Comp.Ratio $\uparrow$ & 68.83 & 52.59 & 66.42 & 6.16 & 4.32 & 6.05 & 57.25 & 52.29 & 62.31 \\
      & Depth L1 $\downarrow$ & 14.85 & 19.02 & 18.74 & 164.59 & 170.83 & 159.30 & 14.49 & 14.98 & 14.67 \\
      \midrule

      \multirow{4}{*}{LoopSplat~\cite{loopsplat} }
      & Acc. $\downarrow$ & 6.69 & \second{5.77} & 7.45 & 56.63 & 8707.48 & 87.06 & 5.68 & 4.69 & 6.60 \\
      & Comp. $\downarrow$ & 9.48 & 9.45 & 10.76 & 36.27 & 786.43 & 117.81 & 5.52 & \second{5.11} & 6.31 \\
      & Comp.Ratio $\uparrow$ & \second{89.57} & \best{93.07} & 83.31 & 21.64 & 0.00 & 7.93 & 61.39 & 64.92 & 54.16 \\
      & Depth L1 $\downarrow$ & \second{10.99} & 12.86 & \second{10.41} & \second{6.79} & \second{7.17} & \second{7.03} & \best{1.28} & \best{3.01} & \best{1.08} \\
      \midrule

      \multirow{4}{*}{Ours}
      & Acc. $\downarrow$ & \best{1.71} & \best{2.72} & \best{1.51} & \best{1.98} & \best{3.12} & \best{2.44} & \best{1.48} & \best{2.31} & \best{1.96} \\
      & Comp. $\downarrow$ & \best{1.29} & \best{2.32} & \best{0.98} & \best{1.83} & \best{3.67} & \best{2.85} & \best{1.29} & \best{2.43} & \best{2.09} \\
      & Comp.Ratio $\uparrow$ & \best{98.00} & \second{91.31} & \best{98.74} & \best{96.30} & \best{87.74} & \best{94.20} & \best{98.20} & \best{92.03} & \best{96.21} \\
      & Depth L1 $\downarrow$ & \best{1.79} & \best{7.95} & \best{2.22} & \best{2.50} & \best{5.48} & \best{5.81} & \second{1.34} & \second{4.14} & \second{2.05} \\
      \bottomrule
    \end{tabular}
  }
  \vspace{4pt}
  \captionsetup{justification=centering,singlelinecheck=false}
  \caption{Geometric reconstruction on DEV-Indoors.
Accuracy, completion, and depth L1 are reported in cm;
completion ratio is reported as a percentage.}
  \label{tab:dev_geometry}
\end{table}

%% file: tex/06_overview_dataset.tex
\begin{table*}[!t]
    \centering
    \caption{Overview of the EventGS-SLAM Challenging Dataset}
    \label{tab:eventgs_dataset}

    \scriptsize
    \setlength{\tabcolsep}{3.5pt}
    \renewcommand{\arraystretch}{1.12}
    \resizebox{\textwidth}{!}{%
    \begin{tabular}{lccccccc}
        \toprule
        \textbf{Sequence}
        & \textbf{Duration}
        & \textbf{Sensor}
        & \textbf{Return}
        & \textbf{Exposure/Gain}
        & \textbf{Long}
        & \textbf{Nearby}
        & \textbf{Scene} \\

        & \textbf{(sec)}
        & \textbf{Degradation}
        & \textbf{Origin}
        & \textbf{Mode}
        & \textbf{Exposure}
        & \textbf{Surface}
        & \textbf{Characteristics} \\
        \midrule

        Meeting Room 01 & 115.2 & Camera & $\checkmark$ & Auto / Auto & & $\checkmark$ & Illumination Variation, Blur \\ 
        Meeting Room 02 & 63.6 & -- & $\checkmark$ & Fixed / Fixed & & $\checkmark$ & Bright \\ 
        Meeting Room 03 & 80.2 & Camera & $\checkmark$ & Fixed / Fixed & & $\checkmark$ & Dark \\ 
        Meeting Room 04 & 111.5 & Camera & $\checkmark$ & Fixed / Fixed & $\checkmark$ & $\checkmark$ & Bright, Blur \\ 

        \addlinespace[2pt]

        Lab 01 & 58.4 & Camera & \ding{55} & Fixed / Fixed & $\checkmark$ & $\checkmark$ & Bright\\ 
        Lab 02 & 81.2 & Camera & $\checkmark$ & Auto / Auto & $\checkmark$ & $\checkmark$ & Illumination Variation, Blur \\ 
        Lab 03 & 74 & Camera & $\checkmark$ & Fixed / Fixed &  & $\checkmark$ & Dark \\ 
        Lab 04 & 88.4 & Camera & $\checkmark$ & Auto / Auto & $\checkmark$ & $\checkmark$ & Bright,Blur \\ 
        \addlinespace[2pt]

        Link Corridor 01 & 79.2 & Camera, LiDAR & \ding{55} & Fixed / Fixed & $\checkmark$ & & Bright, Blur, Textureless \\ 
        Link Corridor 02 & 352.1 & Camera, LiDAR & \ding{55} & Auto / Fixed & $\checkmark$ & & Illumination Variation, Blur, Textureless \\ 

        \addlinespace[2pt]

        Office Area 01 & 184.6 & Camera & \ding{55} & Fixed / Fixed & & $\checkmark$ & Dark \\ 

        \midrule
        \textbf{Total}
        & \textbf{1288.4}
        & Camera, LiDAR
        & $\checkmark$ / \ding{55}
        & Auto (Fixed) / Auto (Fixed)
        & $\checkmark$
        & $\checkmark$
        & Illumination Variation, Bright, Blur, Dark, Textureless \\
        \bottomrule

    \end{tabular}
    }
\end{table*}

%% file: tex/07_real_ate.tex
\begin{table}[!tbp]
  \centering
  \setlength{\tabcolsep}{1.1pt}
  \renewcommand{\arraystretch}{1.08}

  \resizebox{\columnwidth}{!}{%
    \begin{tabular}{lcccccccccccc}
    \toprule
    Method & M01 & M02 & M03 & M04
    & L01 & L02 & L03 & L04 & LC01 & LC02 & OA01 & Avg. \\
    \midrule
    NICE-SLAM & 274.80 & 306.56 & 260.94 & 115.56 & 63.81 & 124.29 & 151.84 & 136.88 & 1010.79 & 972.88 & 375.53 & 344.90 \\
    \midrule
    Co-SLAM & 263.19 & 262.21 & \second{180.34} & 326.29 & 74.17 & 136.76 & \second{117.21} & 144.57 & 940.11 & 730.81 & 260.62 & 312.39 \\
    \midrule
    ESLAM & 171.50 & 197.58 & 243.05 & 324.35 & 133.41 & 157.66 & 174.15 & 138.09 & \second{763.86} & 942.08 & 401.03 & 331.52 \\
    \midrule
    MonoGS & \second{15.90} & \second{34.30} & 263.93 & \second{19.21} & \best{8.92} & \second{51.93} & 167.06 & \second{33.70} & 944.25 & \second{523.71} & \second{241.82} & \second{209.52} \\
    \midrule
    SplaTAM & 374.37 & 178.42 & 236.70 & 297.67 & 186.45 & 178.94 & 178.07 & 151.17 & 1047.82 & 776.15 & 556.68 & 378.40 \\
    \midrule
    LoopSplat & 43.66 & 49.06 & 335.65 & 49.44 & 108.89 & 187.76 & --- & 138.16 & 1113.07 & 1011.30 & 367.89 & --- \\
    \midrule
    Ours & \best{13.53} & \best{28.00} & \best{55.92} & \best{18.65} & \second{22.96} & \best{26.46} & \best{46.98} & \best{27.16} & \best{77.31} & \best{113.90} & \best{230.77} & \best{60.15} \\
    \bottomrule
    \end{tabular}%
  }

  \vspace{4pt}
  \captionsetup{justification=centering,singlelinecheck=false}
  \caption{Real-world tracking (ATE RMSE in cm) after Sim(3) alignment to a FAST-LIO-estimated reference trajectory. M, L, LC, and OA denote Meeting Room, Lab, Link Corridor, and Office Area, respectively. Averages cover all 11 sequences; a dash denotes an unavailable result.}
  \label{tab:real_ate_sim3}
\end{table}

%% file: egbib.bib
@String(CVPR = {Proceedings of the IEEE/CVF Conference on Computer Vision and Pattern Recognition (CVPR)})

@String(ICCV = {Proceedings of the IEEE/CVF International Conference on Computer Vision (ICCV)})

@String(ECCV = {Proceedings of the European Conference on Computer Vision (ECCV)})

@String(CVPRW = {Proceedings of the IEEE/CVF Conference on Computer Vision and Pattern Recognition Workshops (CVPRW)})

@inproceedings{imap,
  author       = {Sucar, Edgar and Liu, Shikun and Ortiz, Joseph and Davison, Andrew J.},
  title        = {{iMAP}: Implicit Mapping and Positioning in Real-Time},
  booktitle    = {Proceedings of the IEEE/CVF International Conference on Computer Vision (ICCV)},
  pages        = {6229--6238},
  month        = oct,
  year         = {2021}
}

@inproceedings{NeRF,
  author       = {Mildenhall, Ben and Srinivasan, Pratul P. and Tancik, Matthew and Barron, Jonathan T. and Ramamoorthi, Ravi and Ng, Ren},
  title        = {{NeRF}: Representing Scenes as Neural Radiance Fields for View Synthesis},
  booktitle    = {Proceedings of the European Conference on Computer Vision (ECCV)},
  pages        = {405--421},
  year         = {2020},
  doi          = {10.1007/978-3-030-58452-8_24}
}

@inproceedings{niceslam,
  author       = {Zhu, Zihan and Peng, Songyou and Larsson, Viktor and Xu, Weiwei and Bao, Hujun and Cui, Zhaopeng and Oswald, Martin R. and Pollefeys, Marc},
  title        = {{NICE-SLAM}: Neural Implicit Scalable Encoding for {SLAM}},
  booktitle    = {Proceedings of the IEEE/CVF Conference on Computer Vision and Pattern Recognition (CVPR)},
  pages        = {12786--12796},
  month        = jun,
  year         = {2022}
}

@article{replica,
  author       = {Straub, Julian and Whelan, Thomas and Ma, Lingni and Chen, Yufan and Wijmans, Erik and Green, Simon and Engel, Jakob J and Mur-Artal, Raul and Ren, Carl and Verma, Shobhit and others},
  title        = {The {Replica} dataset: A digital {Replica} of indoor spaces},
  journal      = {arXiv preprint arXiv:1906.05797},
  year         = {2019}
}

@article{orbslam,
  author       = {Mur-Artal, Raúl and Montiel, J. M. M. and Tardós, Juan D.},
  title        = {{ORB-SLAM}: A Versatile and Accurate Monocular {SLAM} System},
  journal      = {IEEE Transactions on Robotics},
  volume       = {31},
  number       = {5},
  pages        = {1147--1163},
  year         = {2015},
  doi          = {10.1109/TRO.2015.2463671}
}

@inproceedings{dtam,
  author       = {Newcombe, Richard A and Lovegrove, Steven J and Davison, Andrew J},
  title        = {{DTAM}: Dense tracking and mapping in real-time},
  booktitle    = {Proceedings of the IEEE International Conference on Computer Vision (ICCV)},
  pages        = {2320--2327},
  year         = {2011}
}

@inproceedings{kinectfusion,
  author       = {Izadi, Shahram and Kim, David and Hilliges, Otmar and Molyneaux, David and Newcombe, Richard and Kohli, Pushmeet and Shotton, Jamie and Hodges, Steve and Freeman, Dustin and Davison, Andrew and others},
  title        = {{KinectFusion}: real-time {3D} reconstruction and interaction using a moving depth camera},
  booktitle    = {Proceedings of the ACM Symposium on User Interface Software and Technology (UIST)},
  pages        = {559--568},
  year         = {2011}
}

@inproceedings{eslam,
  author       = {Johari, Mohammad Mahdi and Carta, Camilla and Fleuret, Fran{\c{c}}ois},
  title        = {{ESLAM}: Efficient dense {SLAM} system based on hybrid representation of signed distance fields},
  booktitle    = {Proceedings of the IEEE/CVF Conference on Computer Vision and Pattern Recognition (CVPR)},
  pages        = {17408--17419},
  year         = {2023}
}

@inproceedings{coslam,
  author       = {Wang, Hengyi and Wang, Jingwen and Agapito, Lourdes},
  title        = {{Co-SLAM}: Joint Coordinate and Sparse Parametric Encodings for Neural Real-Time {SLAM}},
  booktitle    = {Proceedings of the IEEE/CVF Conference on Computer Vision and Pattern Recognition (CVPR)},
  pages        = {13293--13302},
  year         = {2023}
}

@article{prosgnerf,
  author       = {Deng, Tianchen and Wang, Yanbo and Liu, Yejia and Su, Chenpeng and Wang, Jingchuan and Wang, Hesheng and Wang, Danwei and Lo, Shao-Yuan and Chen, Weidong},
  title        = {{ProSGNeRF}: Progressive Dynamic Neural Scene Graph with Frequency Modulated Foundation Model in Urban Scenes},
  journal      = {International Journal of Computer Vision},
  volume       = {134},
  number       = {8},
  eid          = {365},
  year         = {2026},
  doi          = {10.1007/s11263-026-02962-5},
  note         = {Art. no. 365}
}

@inproceedings{plgslam,
  author       = {Deng, Tianchen and Shen, Guole and Qin, Tong and Wang, Jianyu and Zhao, Wentao and Wang, Jingchuan and Wang, Danwei and Chen, Weidong},
  title        = {{PLGSLAM}: Progressive neural scene represenation with local to global bundle adjustment},
  booktitle    = {Proceedings of the IEEE/CVF Conference on Computer Vision and Pattern Recognition (CVPR)},
  pages        = {19657--19666},
  year         = {2024}
}

@inproceedings{goslam,
  author       = {Zhang, Youmin and Tosi, Fabio and Mattoccia, Stefano and Poggi, Matteo},
  title        = {{GO-SLAM}: Global optimization for consistent {3D} instant reconstruction},
  booktitle    = {Proceedings of the IEEE/CVF International Conference on Computer Vision (ICCV)},
  pages        = {3727--3737},
  year         = {2023}
}

@inproceedings{droidslam,
  author       = {Teed, Zachary and Deng, Jia},
  title        = {{DROID-SLAM}: Deep visual {SLAM} for monocular, stereo, and {RGB-D} cameras},
  booktitle    = {Advances in Neural Information Processing Systems},
  volume       = {34},
  pages        = {16558--16569},
  year         = {2021}
}

@inproceedings{splatam,
  author       = {Keetha, Nikhil and Karhade, Jay and Jatavallabhula, Krishna Murthy and Yang, Gengshan and Scherer, Sebastian and Ramanan, Deva and Luiten, Jonathon},
  title        = {{SplaTAM}: Splat Track \& Map {3D} Gaussians for Dense {RGB-D} {SLAM}},
  booktitle    = {Proceedings of the IEEE/CVF Conference on Computer Vision and Pattern Recognition (CVPR)},
  pages        = {21357--21366},
  year         = {2024}
}

@article{3dgs,
  author       = {Kerbl, Bernhard and Kopanas, Georgios and Leimk{\"u}hler, Thomas and Drettakis, George},
  title        = {{3D} Gaussian Splatting for Real-Time Radiance Field Rendering},
  journal      = {ACM Transactions on Graphics},
  volume       = {42},
  number       = {4},
  pages        = {1--14},
  year         = {2023},
  doi          = {10.1145/3592433},
  note         = {Art. no. 139}
}

@article{dso,
  author       = {Engel, Jakob and Koltun, Vladlen and Cremers, Daniel},
  title        = {Direct sparse odometry},
  journal      = {IEEE Transactions on Pattern Analysis and Machine Intelligence},
  volume       = {40},
  number       = {3},
  pages        = {611--625},
  year         = {2018},
  publisher    = {IEEE}
}

@inproceedings{loopyslam,
  author       = {Liso, Lorenzo and Sandstr{\"o}m, Erik and Yugay, Vladimir and Van Gool, Luc and Oswald, Martin R},
  title        = {{Loopy-SLAM}: Dense neural {SLAM} with loop closures},
  booktitle    = {Proceedings of the IEEE/CVF Conference on Computer Vision and Pattern Recognition (CVPR)},
  pages        = {20363--20373},
  year         = {2024}
}

@inproceedings{monogs,
  author       = {Matsuki, Hidenobu and Murai, Riku and Kelly, Paul HJ and Davison, Andrew J},
  title        = {Gaussian splatting {SLAM}},
  booktitle    = {Proceedings of the IEEE/CVF Conference on Computer Vision and Pattern Recognition (CVPR)},
  pages        = {18039--18048},
  year         = {2024}
}

@article{gaussianslam,
  author       = {Yugay, Vladimir and Li, Yue and Gevers, Theo and Oswald, Martin R},
  title        = {{Gaussian-SLAM}: Photo-realistic Dense {SLAM} with Gaussian Splatting},
  journal      = {arXiv preprint arXiv:2312.10070},
  year         = {2023}
}

@inproceedings{gsslam,
  author       = {Yan, Chi and Qu, Delin and Xu, Dan and Zhao, Bin and Wang, Zhigang and Wang, Dong and Li, Xuelong},
  title        = {{GS-SLAM}: Dense Visual {SLAM} with {3D} Gaussian Splatting},
  booktitle    = {Proceedings of the IEEE/CVF Conference on Computer Vision and Pattern Recognition (CVPR)},
  pages        = {19595--19604},
  year         = {2024},
  doi          = {10.1109/CVPR52733.2024.01853}
}

@inproceedings{sgsslam,
  author       = {Li, Mingrui and Liu, Shuhong and Zhou, Heng and Zhu, Guohao and Cheng, Na and Deng, Tianchen and Wang, Hongyu},
  title        = {{SGS-SLAM}: Semantic gaussian splatting for neural dense {SLAM}},
  booktitle    = {Proceedings of the European Conference on Computer Vision (ECCV)},
  pages        = {163--179},
  year         = {2025}
}

@article{elasticfusion,
  author       = {Whelan, Thomas and Salas-Moreno, Renato F and Glocker, Ben and Davison, Andrew J and Leutenegger, Stefan},
  title        = {{ElasticFusion}: Real-time dense {SLAM} and light source estimation},
  journal      = {The International Journal of Robotics Research},
  volume       = {35},
  number       = {14},
  pages        = {1697--1716},
  year         = {2016},
  publisher    = {SAGE Publications Sage UK: London, England}
}

@inproceedings{loopsplat,
  author       = {Zhu, Liyuan and Li, Yue and Sandstr{\"o}m, Erik and Huang, Shengyu and Schindler, Konrad and Armeni, Iro},
  title        = {{LoopSplat}: Loop Closure by Registering {3D} Gaussian Splats},
  booktitle    = {Proceedings of the International Conference on 3D Vision (3DV)},
  pages        = {156--167},
  year         = {2025},
  doi          = {10.1109/3DV66043.2025.00020}
}

@article{neslam,
  author       = {Deng, Tianchen and Wang, Yanbo and Xie, Hongle and Wang, Hesheng and Guo, Rui and Wang, Jingchuan and Wang, Danwei and Chen, Weidong},
  title        = {{NeSLAM}: Neural Implicit Mapping and Self-Supervised Feature Tracking With Depth Completion and Denoising},
  journal      = {IEEE Transactions on Automation Science and Engineering},
  volume       = {22},
  pages        = {12309--12321},
  year         = {2025},
  doi          = {10.1109/TASE.2025.3541064}
}

@article{mgslam,
  author       = {Liu, Shuhong and Deng, Tianchen and Zhou, Heng and Li, Liuzhuozheng and Wang, Hongyu and Wang, Danwei and Li, Mingrui},
  title        = {{MG-SLAM}: Structure Gaussian Splatting {SLAM} With {Manhattan} World Hypothesis},
  journal      = {IEEE Transactions on Automation Science and Engineering},
  volume       = {22},
  pages        = {17034--17049},
  year         = {2025},
  doi          = {10.1109/TASE.2025.3575772}
}

@inproceedings{mast3r,
  author       = {Leroy, Vincent and Cabon, Yohann and Revaud, J{\'e}r{\^o}me},
  title        = {Grounding image matching in {3D} with {MASt3R}},
  booktitle    = {Proceedings of the European Conference on Computer Vision (ECCV)},
  pages        = {71--91},
  year         = {2024}
}

@inproceedings{mast3rslam,
  author       = {Murai, Riku and Dexheimer, Eric and Davison, Andrew J.},
  title        = {{MASt3R-SLAM}: Real-Time Dense {SLAM} with {3D} Reconstruction Priors},
  booktitle    = {Proceedings of the IEEE/CVF Conference on Computer Vision and Pattern Recognition (CVPR)},
  pages        = {16695--16705},
  year         = {2025}
}

@inproceedings{snislam,
  author       = {Zhu, Siting and Wang, Guangming and Blum, Hermann and Liu, Jiuming and Song, Liang and Pollefeys, Marc and Wang, Hesheng},
  title        = {{SNI-SLAM}: Semantic neural implicit {SLAM}},
  booktitle    = {Proceedings of the IEEE/CVF Conference on Computer Vision and Pattern Recognition (CVPR)},
  pages        = {21167--21177},
  year         = {2024}
}

@inproceedings{tum-rgbd,
  author       = {J. Sturm and N. Engelhard and F. Endres and W. Burgard and D. Cremers},
  title        = {A Benchmark for the Evaluation of {RGB-D} {SLAM} Systems},
  booktitle    = {Proceedings of the IEEE/RSJ International Conference on Intelligent Robots and Systems (IROS)},
  pages        = {573--580},
  month        = oct,
  year         = "2012",
  doi          = {10.1109/IROS.2012.6385773}
}

@article{dinov2,
  author       = {Maxime Oquab and Timoth{\'e}e Darcet and Th{\'e}o Moutakanni and Huy V. Vo and Marc Szafraniec and Vasil Khalidov and Pierre Fernandez and Daniel Haziza and Francisco Massa and Alaaeldin El-Nouby and Mido Assran and Nicolas Ballas and Wojciech Galuba and Russell Howes and Po-Yao Huang and Shang-Wen Li and Ishan Misra and Michael Rabbat and Vasu Sharma and Gabriel Synnaeve and Hu Xu and Herve Jegou and Julien Mairal and Patrick Labatut and Armand Joulin and Piotr Bojanowski},
  title        = {{DINOv2}: Learning Robust Visual Features without Supervision},
  journal      = {Transactions on Machine Learning Research},
  year         = {2024},
  url          = {https://openreview.net/forum?id=a68SUt6zFt},
  issn         = {2835-8856}
}

@article{3dscenerepresentation,
  author       = {Tianchen Deng and Yue Pan and Shenghai Yuan and Dong Li and Chen Wang and Mingrui Li and Long Chen and Lihua Xie and Danwei Wang and Jingchuan Wang and Javier Civera and Hesheng Wang and Weidong Chen},
  title        = {What Is The Best {3D} Scene Representation for Robotics? From Geometric to Foundation Models},
  journal      = {arXiv preprint arXiv:2512.03422},
  year         = {2025}
}

@article{gallego2022event,
  author       = {Gallego, Guillermo and Delbruck, Tobi and Orchard, Garrick and Bartolozzi, Chiara and Taba, Brian and Censi, Andrea and Leutenegger, Stefan and Davison, Andrew J. and Conradt, Jorg and Daniilidis, Kostas and Scaramuzza, Davide},
  title        = {Event-Based Vision: A Survey},
  journal      = {IEEE Transactions on Pattern Analysis and Machine Intelligence},
  volume       = {44},
  number       = {1},
  pages        = {154--180},
  year         = {2022},
  doi          = {10.1109/TPAMI.2020.3008413}
}

@article{lichtsteiner2008128,
  author       = {Lichtsteiner, Patrick and Posch, Christoph and Delbruck, Tobi},
  title        = {A 128 $\times$ 128 120 {dB} 15 $\mu$s Latency Asynchronous Temporal Contrast Vision Sensor},
  journal      = {IEEE Journal of Solid-State Circuits},
  volume       = {43},
  number       = {2},
  pages        = {566--576},
  year         = {2008},
  doi          = {10.1109/JSSC.2007.914337}
}

@article{cadena2016past,
  author       = {Cadena, Cesar and Carlone, Luca and Carrillo, Henry and Latif, Yasir and Scaramuzza, Davide and Neira, Jos{\'e} and Reid, Ian and Leonard, John J},
  title        = {Past, present, and future of simultaneous localization and mapping: Toward the robust-perception age},
  journal      = {IEEE Transactions on Robotics},
  volume       = {32},
  number       = {6},
  pages        = {1309--1332},
  year         = {2016},
  publisher    = {IEEE}
}

@article{gallego2018tracking,
  author       = {Gallego, Guillermo and Lund, Jon E.A. and Mueggler, Elias and Rebecq, Henri and Delbruck, Tobi and Scaramuzza, Davide},
  title        = {Event-Based, {6-DOF} Camera Tracking from Photometric Depth Maps},
  journal      = {IEEE Transactions on Pattern Analysis and Machine Intelligence},
  volume       = {40},
  number       = {10},
  pages        = {2402--2412},
  month        = oct,
  year         = {2018},
  publisher    = {Institute of Electrical and Electronics Engineers (IEEE)},
  doi          = {10.1109/tpami.2017.2769655},
  issn         = {1939-3539}
}

@inproceedings{harris1988combined,
  author       = {Harris, Chris and Stephens, Mike},
  title        = {A combined corner and edge detector},
  booktitle    = {Proceedings of the Alvey Vision Conference},
  address      = {Manchester, UK},
  pages        = {147--151},
  year         = {1988}
}

@inproceedings{rosten2006machine,
  author       = {Rosten, Edward and Drummond, Tom},
  title        = {Machine learning for high-speed corner detection},
  booktitle    = {Proceedings of the European Conference on Computer Vision (ECCV)},
  pages        = {430--443},
  year         = {2006}
}

@article{alzugaray2018asynchronous,
  author       = {Alzugaray, Ignacio and Chli, Margarita},
  title        = {Asynchronous corner detection and tracking for event cameras in real time},
  journal      = {IEEE Robotics and Automation Letters},
  volume       = {3},
  number       = {4},
  pages        = {3177--3184},
  year         = {2018},
  publisher    = {IEEE}
}

@inproceedings{li2019fa,
  author       = {Li, Ruoxiang and Shi, Dianxi and Zhang, Yongjun and Li, Kaiyue and Li, Ruihao},
  title        = {{FA-Harris}: A fast and asynchronous corner detector for event cameras},
  booktitle    = {Proceedings of the IEEE/RSJ International Conference on Intelligent Robots and Systems (IROS)},
  pages        = {6223--6229},
  year         = {2019}
}

@inproceedings{hadviger2021feature,
  author       = {Hadviger, Antea and Cvi{\v{s}}i{\'c}, Igor and Markovi{\'c}, Ivan and Vra{\v{z}}i{\'c}, Sacha and Petrovi{\'c}, Ivan},
  title        = {Feature-based event stereo visual odometry},
  booktitle    = {Proceedings of the European Conference on Mobile Robots (ECMR)},
  pages        = {1--6},
  year         = {2021}
}

@inproceedings{kim2016realtime,
  author       = {Kim, Hanme and Leutenegger, Stefan and Davison, Andrew J},
  title        = {Real-time {3D} reconstruction and {6-DOF} tracking with an event camera},
  booktitle    = {Proceedings of the European Conference on Computer Vision (ECCV)},
  pages        = {349--364},
  year         = {2016}
}

@article{rebecq2017evo,
  author       = {Rebecq, Henri and Horstsch{\"a}fer, Timo and Gallego, Guillermo and Scaramuzza, Davide},
  title        = {{EVO}: A geometric approach to event-based {6-DOF} parallel tracking and mapping in real time},
  journal      = {IEEE Robotics and Automation Letters},
  volume       = {2},
  number       = {2},
  pages        = {593--600},
  year         = {2017},
  publisher    = {IEEE}
}

@article{mueggler2018continuous,
  author       = {Mueggler, Elias and Gallego, Guillermo and Rebecq, Henri and Scaramuzza, Davide},
  title        = {Continuous-time visual-inertial odometry for event cameras},
  journal      = {IEEE Transactions on Robotics},
  volume       = {34},
  number       = {6},
  pages        = {1425--1440},
  year         = {2018},
  publisher    = {IEEE}
}

@article{zhou2021event,
  author       = {Zhou, Yi and Gallego, Guillermo and Shen, Shaojie},
  title        = {Event-based stereo visual odometry},
  journal      = {IEEE Transactions on Robotics},
  volume       = {37},
  number       = {5},
  pages        = {1433--1450},
  year         = {2021},
  publisher    = {IEEE}
}

@article{chen2023esvio,
  author       = {Chen, Peiyu and Guan, Weipeng and Lu, Peng},
  title        = {{ESVIO}: Event-based stereo visual inertial odometry},
  journal      = {IEEE Robotics and Automation Letters},
  volume       = {8},
  number       = {6},
  pages        = {3661--3668},
  year         = {2023},
  publisher    = {IEEE}
}

@inproceedings{niu2024imu,
  author       = {Niu, Junkai and Zhong, Sheng and Zhou, Yi},
  title        = {{IMU}-aided event-based stereo visual odometry},
  booktitle    = {Proceedings of the IEEE International Conference on Robotics and Automation (ICRA)},
  pages        = {11977--11983},
  year         = {2024}
}

@article{niu2025esvo2,
  author       = {Niu, Junkai and Zhong, Sheng and Lu, Xiuyuan and Shen, Shaojie and Gallego, Guillermo and Zhou, Yi},
  title        = {{ESVO2}: Direct visual-inertial odometry with stereo event cameras},
  journal      = {IEEE Transactions on Robotics},
  volume       = {41},
  pages        = {2164--2183},
  year         = {2025},
  publisher    = {IEEE},
  doi          = {10.1109/TRO.2025.3548523}
}

@article{ghosh2022multi,
  author       = {Ghosh, Suman and Gallego, Guillermo},
  title        = {Multi-Event-Camera Depth Estimation and Outlier Rejection by Refocused Events Fusion},
  journal      = {Advanced Intelligent Systems},
  volume       = {4},
  number       = {12},
  eid          = {2200221},
  year         = {2022},
  publisher    = {Wiley Online Library},
  note         = {Art. no. 2200221}
}

@inproceedings{klenk2024deep,
  author       = {Klenk, Simon and Motzet, Marvin and Koestler, Lukas and Cremers, Daniel},
  title        = {Deep event visual odometry},
  booktitle    = {Proceedings of the International Conference on 3D Vision (3DV)},
  pages        = {739--749},
  year         = {2024}
}

@inproceedings{guan2025deio,
  author       = {Guan, Weipeng and Lin, Fuling and Chen, Peiyu and Lu, Peng},
  title        = {{DEIO}: Deep event inertial odometry},
  booktitle    = {Proceedings of the IEEE/CVF International Conference on Computer Vision Workshops (ICCVW)},
  pages        = {4665--4674},
  year         = {2025}
}

@article{zhong2025deep,
  author       = {Zhong, Sheng and Niu, Junkai and Zhou, Yi},
  title        = {Deep visual odometry for stereo event cameras},
  journal      = {IEEE Robotics and Automation Letters},
  volume       = {10},
  number       = {11},
  pages        = {11078--11085},
  year         = {2025},
  publisher    = {IEEE},
  doi          = {10.1109/LRA.2025.3609095}
}

@inproceedings{zhu2019unsupervised,
  author       = {Zhu, Alex Zihao and Yuan, Liangzhe and Chaney, Kenneth and Daniilidis, Kostas},
  title        = {Unsupervised event-based learning of optical flow, depth, and egomotion},
  booktitle    = {Proceedings of the IEEE/CVF Conference on Computer Vision and Pattern Recognition (CVPR)},
  pages        = {989--997},
  year         = {2019}
}

@inproceedings{ye2020unsupervised,
  author       = {Ye, Chengxi and Mitrokhin, Anton and Ferm{\"u}ller, Cornelia and Yorke, James A and Aloimonos, Yiannis},
  title        = {Unsupervised learning of dense optical flow, depth and egomotion with event-based sensors},
  booktitle    = {Proceedings of the IEEE/RSJ International Conference on Intelligent Robots and Systems (IROS)},
  pages        = {5831--5838},
  year         = {2020}
}

@article{klenk2023nerf,
  author       = {Klenk, Simon and Koestler, Lukas and Scaramuzza, Davide and Cremers, Daniel},
  title        = {{E-NeRF}: Neural radiance fields from a moving event camera},
  journal      = {IEEE Robotics and Automation Letters},
  volume       = {8},
  number       = {3},
  pages        = {1587--1594},
  year         = {2023},
  publisher    = {IEEE}
}

@inproceedings{rudnev2023eventnerf,
  author       = {Rudnev, Viktor and Elgharib, Mohamed and Theobalt, Christian and Golyanik, Vladislav},
  title        = {{EventNeRF}: Neural radiance fields from a single colour event camera},
  booktitle    = {Proceedings of the IEEE/CVF Conference on Computer Vision and Pattern Recognition (CVPR)},
  pages        = {4992--5002},
  year         = {2023}
}

@inproceedings{low2023robust,
  author       = {Low, Weng Fei and Lee, Gim Hee},
  title        = {Robust {e-NeRF}: {NeRF} from sparse \& noisy events under non-uniform motion},
  booktitle    = {Proceedings of the IEEE/CVF International Conference on Computer Vision (ICCV)},
  pages        = {18335--18346},
  year         = {2023}
}

@inproceedings{qi2023e2nerf,
  author       = {Qi, Yunshan and Zhu, Lin and Zhang, Yu and Li, Jia},
  title        = {{E2NeRF}: Event enhanced neural radiance fields from blurry images},
  booktitle    = {Proceedings of the IEEE/CVF International Conference on Computer Vision (ICCV)},
  pages        = {13254--13264},
  year         = {2023}
}

@inproceedings{cannici2024mitigating,
  author       = {Cannici, Marco and Scaramuzza, Davide},
  title        = {Mitigating motion blur in neural radiance fields with events and frames},
  booktitle    = {Proceedings of the IEEE/CVF Conference on Computer Vision and Pattern Recognition (CVPR)},
  pages        = {9286--9296},
  year         = {2024}
}

@inproceedings{pan2019bringing,
  author       = {Pan, Liyuan and Scheerlinck, Cedric and Yu, Xin and Hartley, Richard and Liu, Miaomiao and Dai, Yuchao},
  title        = {Bringing a blurry frame alive at high frame-rate with an event camera},
  booktitle    = {Proceedings of the IEEE/CVF Conference on Computer Vision and Pattern Recognition (CVPR)},
  pages        = {6820--6829},
  year         = {2019}
}

@inproceedings{bhattacharya2024evdnerf,
  author       = {Bhattacharya, Anish and Madaan, Ratnesh and Cladera, Fernando and Vemprala, Sai and Bonatti, Rogerio and Daniilidis, Kostas and Kapoor, Ashish and Kumar, Vijay and Matni, Nikolai and Gupta, Jayesh K},
  title        = {{EvDNeRF}: Reconstructing event data with dynamic neural radiance fields},
  booktitle    = {Proceedings of the IEEE/CVF Winter Conference on Applications of Computer Vision (WACV)},
  pages        = {5846--5855},
  year         = {2024}
}

@inproceedings{enslam,
  author       = {Qu, Delin and Yan, Chi and Wang, Dong and Yin, Jie and Chen, Qizhi and Xu, Dan and Zhang, Yiting and Zhao, Bin and Li, Xuelong},
  title        = {Implicit Event-{RGBD} Neural {SLAM}},
  booktitle    = {Proceedings of the IEEE/CVF Conference on Computer Vision and Pattern Recognition (CVPR)},
  pages        = {19584--19594},
  year         = {2024}
}

@article{egsslam,
  author       = {Chen, Siyu and Yuan, Shenghai and Nguyen, Thien-Minh and Huang, Zhuyu and Shi, Chenyang and Jing, Jin and Xie, Lihua},
  title        = {{EGS-SLAM}: {RGB-D} Gaussian Splatting {SLAM} With Events},
  journal      = {IEEE Robotics and Automation Letters},
  volume       = {10},
  number       = {10},
  pages        = {10003--10010},
  year         = {2025},
  doi          = {10.1109/LRA.2025.3598665}
}

@inproceedings{eslnet,
  author       = {Wang, Bishan and He, Jingwei and Yu, Lei and Xia, Gui-Song and Yang, Wen},
  title        = {Event Enhanced High-Quality Image Recovery},
  booktitle    = {Proceedings of the European Conference on Computer Vision (ECCV)},
  pages        = {155--171},
  year         = {2020},
  doi          = {10.1007/978-3-030-58601-0_10}
}

@inproceedings{inceventgs,
  author       = {Huang, Jian and Dong, Chengrui and Chen, Xuanhua and Liu, Peidong},
  title        = {{IncEventGS}: Pose-Free Gaussian Splatting from a Single Event Camera},
  booktitle    = {Proceedings of the IEEE/CVF Conference on Computer Vision and Pattern Recognition (CVPR)},
  pages        = {26933--26942},
  year         = {2025}
}

@inproceedings{splatslam,
  author       = {Sandstr{\"o}m, Erik and Zhang, Ganlin and Tateno, Keisuke and Oechsle, Michael and Niemeyer, Michael and Zhang, Youmin and Patel, Manthan and Van Gool, Luc and Oswald, Martin and Tombari, Federico},
  title        = {{Splat-SLAM}: Globally Optimized {RGB}-only {SLAM} with {3D} Gaussians},
  booktitle    = {Proceedings of the IEEE/CVF Conference on Computer Vision and Pattern Recognition Workshops (CVPRW)},
  pages        = {1686--1697},
  year         = {2025}
}

@article{mbaslam,
  author       = {Wang, Peng and Zhao, Lingzhe and Zhang, Yin and Zhao, Shiyu and Liu, Peidong},
  title        = {{MBA-SLAM}: Motion Blur Aware Dense Visual {SLAM} With Radiance Fields Representation},
  journal      = {IEEE Transactions on Pattern Analysis and Machine Intelligence},
  volume       = {47},
  number       = {12},
  pages        = {11168--11186},
  year         = {2025},
  doi          = {10.1109/TPAMI.2025.3596976}
}

@inproceedings{motiongsslam,
  author       = {Hu, Zhiqiang and Huang, Shouren and Ishikawa, Masatoshi},
  title        = {{MotionGS-SLAM}: Event-Modulated Gaussian Splatting for Motion-Blur Robust {SLAM}},
  booktitle    = {Proceedings of the IEEE International Conference on Robotics and Automation (ICRA)},
  pages        = {14592--14599},
  year         = {2026},
  doi          = {10.1109/ICRA57385.2026.11695697}
}

@inproceedings{ma2023deformable,
  author       = {Ma, Qi and Paudel, Danda Pani and Chhatkuli, Ajad and Van Gool, Luc},
  title        = {Deformable Neural Radiance Fields using {RGB} and Event Cameras},
  booktitle    = {Proceedings of the IEEE/CVF International Conference on Computer Vision (ICCV)},
  pages        = {3590--3600},
  year         = {2023}
}

@article{deng2026voxelized,
  author       = {Deng, Tianchen and Nie, Chang and Liu, Shuhong and Wu, Wenhua and Yang, Jianfei and Yuan, Shenghai and Liu, Jiuming and Liu, Zhe and Wang, Danwei and Wang, Hesheng},
  title        = {Voxelized {3D} Gaussian Representation for Dense Visual {SLAM} on Embedded Vision System},
  journal      = {International Journal of Computer Vision},
  volume       = {134},
  number       = {10},
  eid          = {445},
  year         = {2026},
  doi          = {10.1007/s11263-026-03039-z},
  note         = {Art. no. 445}
}
